\documentclass[10pt,twocolumn,letterpaper]{article}

\usepackage{cvpr}              %

\newcommand{\JWnote}[1]{{\color{ForestGreen}{}}}
\newcommand{\KGnote}[1]{{\color{blue}{}}}
\newcommand{\KGnotenew}[1]{{\color{blue}{\bf KG: }#1}}
\newcommand{\KGnotenewer}[1]{{\color{blue}{\bf KG: }#1}}
\newcommand{\JWnotenew}[1]{{\color{ForestGreen}{\bf JW: }#1}}
\newcommand{\JWnotenewer}[1]{{\color{ForestGreen}{\bf JW: }#1}}

\renewcommand{\KGnotenew}[1]{}
\renewcommand{\JWnotenew}[1]{}
\renewcommand{\KGnotenewer}[1]{}
\renewcommand{\JWnotenewer}[1]{}

\newcommand{\JW}{\textcolor{black}}
\newcommand{\JWnew}{\textcolor{orange}}
\newcommand{\KG}{\textcolor{magenta}}
\newcommand{\JWnewer}{\textcolor{purple}}
\newcommand{\KGnewer}{\textcolor{magenta}}

\renewcommand{\JWnew}{\textcolor{black}}
\renewcommand{\KG}{\textcolor{black}}
\renewcommand{\JWnewer}{\textcolor{black}}
\renewcommand{\KGnewer}{\textcolor{black}}

\usepackage{amsmath}

\usepackage{array}
\newcommand{\PreserveBackslash}[1]{\let\temp=\\#1\let\\=\temp}
\newcolumntype{C}[1]{>{\PreserveBackslash\centering}p{#1}}
\newcolumntype{L}[1]{>{\PreserveBackslash\raggedright}p{#1}}
\usepackage{booktabs}
\usepackage{pifont}
\usepackage{multirow}

\usepackage{colortbl}
\usepackage{tcolorbox}
\tcbuselibrary{breakable} %

\definecolor{cvprblue}{rgb}{0.21,0.49,0.74}
\usepackage[pagebackref,breaklinks,colorlinks,allcolors=cvprblue]{hyperref}

\def\confName{CVPR}
\def\confYear{2027}

\title{DreamTeam4D: Collaborative %
Motion Understanding via Forecasting}

\author{Chi Hsuan Wu$^1$, Kumar Ashutosh$^1$, Arjun Somayazulu$^1$, Katie Swisher$^2$ \\ Karthik Balasubramanian$^2$, Rathish Mohan$^2$, Georgios Pavlakos$^1$, Kristen Grauman$^1$ \\ 
University of Texas at Austin$^1$, Amazon$^2$
}

\begin{document}
\maketitle
\begin{abstract}

\vspace{-0.4cm}

Understanding \JW{collaborative group \KG{behavior}} %
is essential for AI agents \JW{to anticipate how to respond to one another and optimize team coordination.} \KG{Whereas existing work focuses on} 
\KG{pedestrian trajectories or specific dyadic (two-person) interactions, %
understanding collaborative behavior entails distinct challenges in}
modeling dynamic motion dependencies and role-specific decisions. To address this gap, we 
\KG{formulate a self-supervised forecasting objective}
for multi-person collaboration understanding. Given 3D body motion histories, our framework jointly models body pose, trajectory, and \JW{attention} 
to %
\KG{forecast both group motion and individual reactions.} Experiments on \KG{six} datasets \JW{across \KG{three diverse collaborative domains---}team sports, group dance, and \KG{shared-space everyday} activities---}show that our approach reduces forecasting error %
9\%\KG{-32\%} over the strongest method, \KG{while handling} 
densely \KG{interactive} scenes with \JW{two to 22 people.} \KG{Beyond forecasting, our model enables analysis of team skill and playing style, role-dependent actions, and group-level coordination patterns---demonstrating how motion prediction can unlock richer understanding of collaborative behavior.}

\footnotetext[1]{Project page: \href{https://vision.cs.utexas.edu/projects/DreamTeam4D/}{https://vision.cs.utexas.edu/projects/DreamTeam4D/}}

\end{abstract}
    
\vspace*{-0.15in}
\section{Introduction}
\label{sec:intro}

People interact with one another every day, from casual conversations to collaborative activities such as team sports, construction work, and cooking in fine dining kitchens. Understanding multi-person collaborative scenes with dense interactions requires reasoning about each person's behavior in relation to their role, shared intention, and interaction partners. \JW{Imagine a ball handler surveying the court, spotting a teammate stepping up to set a screen, and initiating a pick-and-roll. Similarly, chefs in a kitchen anticipate one another's movements and coordinate tasks to prepare a dish together. Such collaboration requires people to continuously perceive the evolving situation, select whom to interact with, and plan their next move according to their roles and group style.}   Learning to model these interdependent behaviors would enable applications such as %
\KG{tactical analysis in team sports, coordination assessment in surgical teams, and human-robot collaboration.}

In this work, we study collaborative group behavior understanding, where people coordinate their actions toward shared goals. Existing multi-person motion research focuses on non-collaborative social interactions~\cite{embody3d, socialgen, towards, interact2ar, InterMask} and crowd behavior~\cite{t2p, mxlstm, SocialLSTM, TOTP, Resonance, w2w}, while existing work on collaborative human behavior remains limited to dyadic \KGnewer{(two-person)} interactions~\cite{comind, indego, core4d, hoh, sketch2colab, CooHOI, Co-object, syncdiff}. In \KGnewer{larger} collaborating groups, modeling motion dependencies becomes more challenging because people coordinate with shifting interaction partners, balancing individual and shared goals according to their roles and group strategies. Capturing these dependencies requires anticipating how one person's actions shape others' subsequent movements.

\begin{figure}[t]
    \centering
    \includegraphics[width=\linewidth]{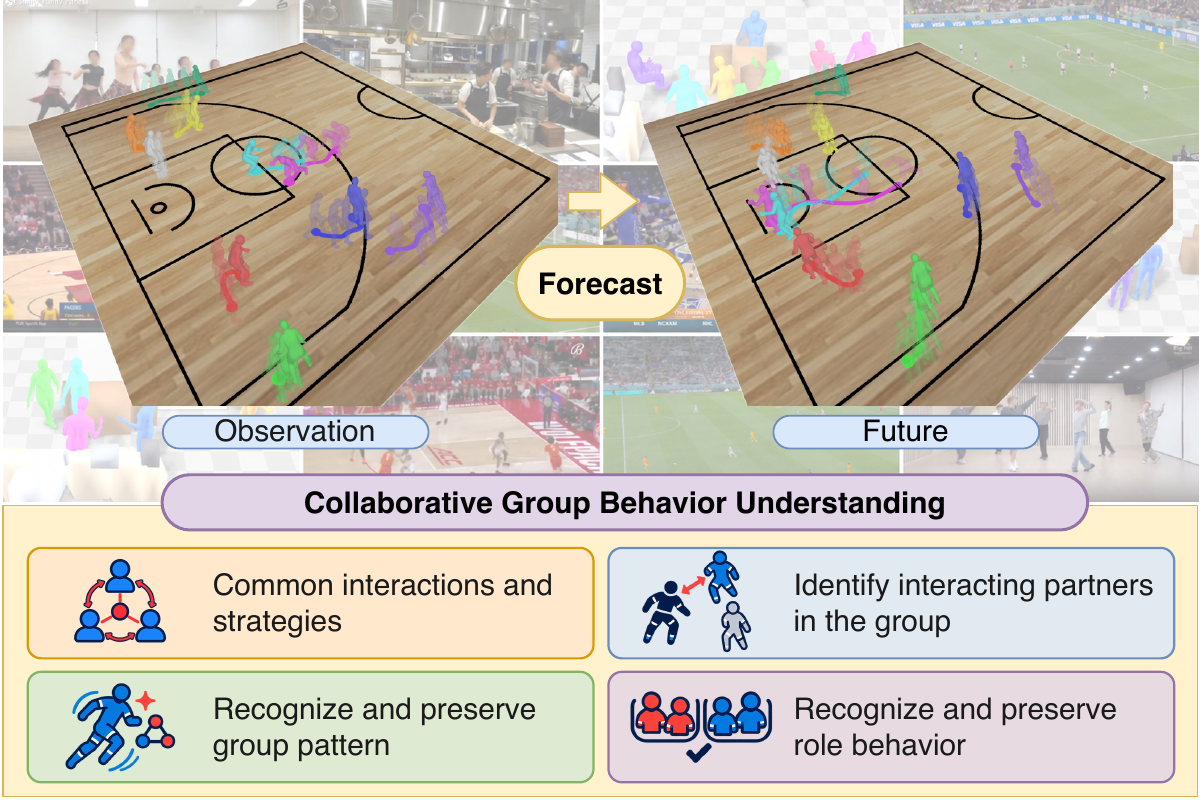}
    \vspace{-0.25in}
    \caption{\textbf{Collaborative behavior understanding.} Collaboration involves shared techniques, interaction partners, group patterns, and role-specific movements. \JW{For example, a basketball player (pink) may initiate a drive, and %
    \KG{other players} (\KG{cyan}, red) may move closer to defend. We show that motion forecasting as a learning objective drives understanding of group collaboration, \KG{across domains like sports, dance, and shared-space everyday activities.}}  } 
    \label{fig:intro}
    \vspace{-0.15in}
\end{figure}

Our key insight is that forecasting group motion provides \JW{a \KG{self-supervised} learning objective} \JW{for collaborative \KG{behavior} understanding.} A forecasting model must infer potential strategies, individual roles, and coordination patterns from people's motion---and translate these understandings to predict future motions. \KG{Hence, a forecasting objective stands to elicit} the influential factors in group collaboration, \KG{without explicit supervision for them.}

\KG{To realize this core insight}, \JWnew{we introduce \emph{DreamTeam4D}}, %
which contributes to learning \KG{collaborative behavior from video} in \KG{four ways}. 
First, we formulate a learning objective that given observed 3D motion histories,  performs (1) \emph{joint motion forecasting}, predicting future body poses and trajectories for all individuals, and (2) \emph{action-conditioned reaction prediction}, predicting the future motion of the remaining individuals given any one person’s %
\KG{hypothetical}  %
motion. Second, we introduce a forecasting model that integrates body pose, trajectory, and human attention to capture evolving interaction dependencies \JW{and supports action-conditioned reaction forecasting.} %
Our model observes the 3D motion histories of all subjects, including their body poses and \KG{ground plane} trajectories, and predicts their future 3D motions without RGB input (see Fig.~\ref{fig:intro}).
\KG{Notably,} \JWnew{by representing who is looking at whom,} our model captures roles and group-level patterns without explicit supervision for these attributes.
\JW{Third, we develop a pipeline that goes beyond \KG{2D} point-based team sports tracking~\cite{soccernet-GSR, soccermaster} to reconstruct full-body 3D multi-person motion in shared coordinates from \KG{in-the-wild} sports broadcast video~\cite{multisports, basket}, \JWnew{yielding 200+ individual-hours across basketball and soccer, about 15 times the \KG{volume} of the previous largest team-sport 3D pose dataset~\cite{worldpose}, which covers only soccer.}} \KG{Finally}, we  
\KG{show how our model unlocks multiple compelling tasks---capturing team-level skill and style of play, inter-person roles and relationships, and group-level spatial coordination and movement synchrony.  In this way, we advance multi-person video models beyond raw forecasting to actual collaboration understanding.}

We evaluate our method \KG{across three distinct collaborative domains}, using six \KG{challenging} datasets covering basketball~\cite{basket, multisports, social-ch}, soccer~\cite{worldpose, multisports}, group dance~\cite{gdance}, and group interactions in an office kitchen~\cite{hik}. \KG{Our experiments consider interactions between as few as two people (e.g., \JWnew{a synchronized Zumba duet}) and as many as 22 people simultaneously (e.g., two soccer teams).}
Compared with the strongest baseline, our model improves motion forecasting error by 9\% for joint forecasting \JWnew{and 32\% for action-conditioned \KG{reaction prediction}. Beyond accuracy, downstream analyses show that our learned motion representations and forecasts %
\KG{automatically recover} 
role relationships and group structure---\KG{for example, discerning the differences between college versus pro style of play, or \JWnew{capturing flow and formation change in dance.} 
}}\KG{We will share all data, code, and models.}

\JW{Overall, this work offers the first comprehensive study of collaborative group motion from video, \KG{establishes motion forecasting as a powerful learning objective thereof}, and %
lays a foundation for AI systems that understand how humans achieve shared goals \KG{in the physical world}.} %

\section{Related work}
\label{sec:related}

\textbf{Multi-person interactions.} Multi-person motion understanding focuses on identifying whom a person is interacting with~\cite{social_MLLM, gazecom}, understanding group events~\cite{group_event, svibench, LLAMMO}, and \JWnew{inferring shared attention targets~\cite{social_saliency}}. Motion forecasting has been studied for individuals~\cite{fiction, uniegomotion, gazemotion, egohuman}, while multi-person motion generation and forecasting address behaviors in social~\cite{PGFormer, stochastic3D, empmp, IAFormer, 3dpw, chi3d, embody3d} and crowd scenes~\cite{t2p, mxlstm, SocialLSTM}. These include motion generation conditioned on text~\cite{intergen, InterMask, TIMotion, MixerMDM, intercmdm, interact2ar}, another person's actions~\cite{armflow, remos, ReMoGen, ReGenNet, humanX, magnet}, and conversation~\cite{seamless, sarah}. Another line of work studies collaborative scenarios such as object handover~\cite{hoh}, object rearrangement~\cite{core4d, syncdiff, Co-object, sketch2colab, twobody}, and learning from the egocentric view~\cite{comind, indego}, but remains limited to dyadic interactions. Other multi-agent methods  study motion planning~\cite{nbody} and task completion in simulation~\cite{CooHOI, teamHOI}, rather than understanding collaboration from real human behavior.

\JW{Despite these advances, forecasting motion in densely collaborating groups remains underexplored. Group collaboration requires anticipating complementary actions shaped by individual roles %
and shared goals. As the number of participants grows, models must identify relevant interaction partners and track their changing influence beyond spatial proximity. \JWnew{Capturing these complex interactions requires more than global attention~\cite{empmp, t2p, magnet} or trajectory similarity~\cite{TBIformer}.} We study collaborative motion understanding through forecasting under these evolving dependencies.} %

\textbf{Team sports.} In team sports, researchers have studied strategic understanding~\cite{svibench, LLAMMO, social-ch}, game state reconstruction~\cite{soccernet-GSR, broadcast2pitch, worldpose, sportscenter}, commentary generation~\cite{soccermaster}, multi-person tracking~\cite{deep-eiou, soccernet-tracking}, group action recognition~\cite{group_event}, and action quality assessment~\cite{group-assessment}. For forecasting tasks, the lack of 3D data has led existing research to be limited to 2D point-based \KG{(ground plane position)} forecasting~\cite{sports-traj, social-mamba, basket_gaze, MoFlow, multi-traj}, which omits the effect of body poses on coordinating motion. 
SVI-Bench~\cite{svibench} introduces benchmarks for \JW{understanding causal events in team sport videos} and 2D player \KG{pixel} inpainting, \JW{and shows that generating %
coherent gameplay remains challenging for current video generation models~\cite{wan, magicmotion, ati}. Its focus on pixel generation complements our study of modeling mutual interactions through 3D body motion. 
Social-CH~\cite{social-ch} forecasts the body motion of five players performing a single basketball drill, %
\KGnewer{whereas we examine more diverse behaviors, as well as the roles and decisions underlying coordination.}
\JWnewer{We study collaborative motion across team sports, group dance, and kitchen activities, and analyze if models capture team relationships, group styles, and coordination patterns.}}

\begin{figure*}[t]
    \centering
    \includegraphics[width=\linewidth]{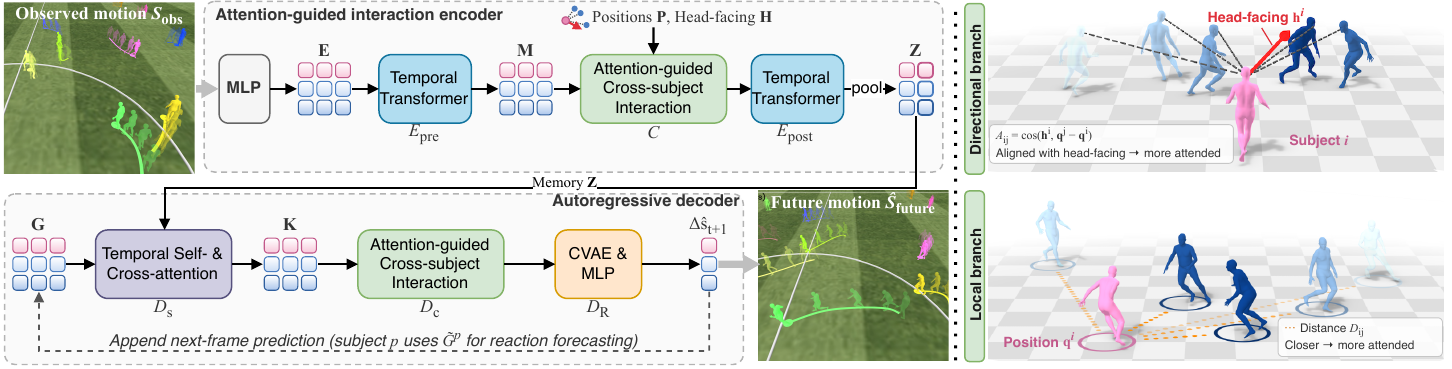}
    \vspace{-0.25in}
    \caption{
    \textbf{Model architecture.}
    \JW{%
    We encode temporal and cross-subject dependencies from poses, trajectories, and human attention, then autoregressively forecast each subject's motion. Attention-guided cross-subject interaction uses a directional branch from attention alignment to identify potential interaction partners and a local branch for spatial proximity. Action-conditioned \KG{reaction} prediction is directly enabled by replacing a player’s predicted motion with %
    \KG{the hypothetical motion---``what if they did this?''---}
    before predicting the next frame.} 
    }
    \label{fig:method}
    \vspace{-0.15in}
\end{figure*}

\textbf{Group-level behavior patterns.} \JW{Beyond predicting how people move, another line of work analyzes group behavioral patterns. Prior work examines individual motion diversity in the group~\cite{Dancecontrollable}, stylistic consistency across people~\cite{groupdancer}, collectiveness and conflict in crowds~\cite{collectiveness, conflict}, and soccer team identification using match statistics, ball possession, and player location distributions~\cite{soccerstyleTeam}. Other work extends single-person skill assessment~\cite{aqa, multi-aqa, fineparser, whosbetter, sportskills, skillsight} to group-level skills, focusing on formation neatness~\cite{dancefix, group-assessment, choreovis}. 
\JWnewer{While prior work characterizes observed behavior, we show that our model's motion forecasting captures individual roles and unexplored group-level patterns, \KGnewer{revealing group structure through prediction.}} %
 }

\section{Method}

\JWnew{We introduce \emph{DreamTeam4D}, a framework for collaborative group behavior understanding, encompassing the problem formulation (Sec.~\ref{sec:motion_forecast_definition}), forecasting model (Sec.~\ref{sec:modeling}), group behavior analyses (Sec.~\ref{sec:downstream_analysis}), and a data pipeline for reconstructing 4D motion from sports broadcast videos (Sec.~\ref{sec:data_pipeline}).}
\JW{We focus on collaborative group activities where individuals continually adapt their movements to one another for the shared goal. These include team sports, where players adapt complementary actions to evolving plays; group dance, where dancers maintain rhythmic synchrony and collective formations; and \KG{shared-space everyday activities}, %
where people coordinate their use of shared resources. Our scope centers on \KG{pose and} motion dependencies, rather than \KG{object manipulation or pedestrian navigation.}}

\subsection{Motion Forecasting in Collaborative Scenes}
\label{sec:motion_forecast_definition}

Given $T$ frames of observed motion $s_{1:T}$ from $N$ \JW{subjects} in a collaborative scene, our goal is to jointly forecast their motion $s_{T:T+t}$ over the next $t$ frames.
In a shared coordinate system, we represent subject $i$ at timestamp $\tau$ using SMPL~\cite{smpl} parameters
$s_{\tau}^{i}
= (\boldsymbol{\theta}_\tau^{i}, \mathbf{p}_\tau^{i})$,
where $\boldsymbol{\theta}_{\tau}^{i}$ denotes the 6D rotations for the 24 body joints, including global root orientation, and
$\mathbf{p}_{\tau}^{i} \in \mathbb{R}^{3}$ denotes the global
root translation. In detail, given the observed motion histories
\vspace{-0.02in}
\begin{equation*}
    \mathcal{S}_{\mathrm{obs}}
    =
    \left(
        \left\{\mathbf{s}_{\tau}^{i}\right\}_{i=1}^{N}
    \right)_{\tau=1}^{T},
\end{equation*}
we aim to learn a forecasting function $\mathcal{F}$ that jointly predicts all players' future motion:
\begin{equation*}
    \widehat{\mathcal{S}}_{\mathrm{future}}
    =
    \mathcal{F}(\mathcal{S}_{\mathrm{obs}})
    =
    \left(
        \left\{
            \hat{s}^i_\tau
        \right\}_{i=1}^{N}
    \right)_{\tau=T+1}^{T+t},
\end{equation*}
such that $\widehat{\mathcal{S}}_{\mathrm{future}}\sim\mathcal{S}_{\mathrm{future}}$.
For conditional reaction prediction, we additionally learn a simulation function $\mathcal{F}_{s}$ that takes the observed histories and player $p$'s ground-truth future motion $\mathbf{s}_{\mathrm{future}}^{p} = (\mathbf{s}_{\tau}^{p})_{\tau=T+1}^{T+t}$ as input and predicts the future motion of all remaining players:
\begin{equation*}
    \widehat{\mathcal{S}}_{\mathrm{future}}^{\setminus p}
    =
    \mathcal{F}_{s}\!\left(
        \mathcal{S}_{\mathrm{obs}},
        \mathbf{s}_{\mathrm{future}}^{p}
    \right)
    =
    \left(
        \left\{
            \hat{s}^i_\tau
        \right\}_{i\neq p}
    \right)_{\tau=T+1}^{T+t}
\end{equation*}
\KG{This variant is valuable for decision-making: given the group's behaviors so far, what would be the effects on the rest of the group if person $p$ takes a given action?}
We use a single fixed SMPL~\cite{smpl} shape parameter $\boldsymbol{\beta}_{0}$ for all subjects, \KG{reflecting that specific individual body shape plays a minimal role in the collaborative behavior.}

Our pose-centric representation captures subjects' articulated motion, spatial relationships, and %
\KG{attention}, \JW{abstracting away visual details such as individual appearance, lighting, and background clutter.} 
\JW{Although RGB cues} can inform motion, reasoning in a shared 3D motion space avoids the cost of pixel-level generation and allows the model to focus on the evolving dependencies among subjects' poses and trajectories.  \KG{In sports specifically, while ball position is ostensibly an important cue, recent work shows that player-centric information can  recover ball location without explicit tracking~\cite{soccer-ball-wacv2026,spot-ball-cvpr2026}, supporting our design choice.}

\subsection{Learning Motion Forecasting}
\label{sec:modeling}

Next, we introduce our approach to learning $\mathcal{F}$ and $\mathcal{F}_s$.
As shown in Fig.~\ref{fig:method}, we design an attention-guided interaction module for the encoder and the decoder that jointly models pose,
trajectory, and human attention to capture behaviorally relevant
dependencies for autoregressive forecasting. 

\vspace*{-0.15in}
\paragraph{Attention-guided interaction encoder.}
At each frame $\tau$, we encode subject $i$'s state with $\mathbf{e}_{\tau}^{i}
    =
    f_{\mathrm{m}}\left(
        \boldsymbol{\theta}_{\tau}^{i},
        \mathbf{p}_{\tau}^{i}
    \right)$, where $f_{\mathrm{m}}$ is a MLP.
Next, we apply a temporal transformer
$\mathcal{E}_{\mathrm{pre}}$ with positional embeddings to each subject's
sequence, followed by an attention-guided cross-subject interaction module
$\mathcal{C}$ that exchanges information among subjects using \emph{head-facing directions} as a %
\KG{representation of} human attention.\footnote{\KG{While head orientation cannot capture precise eye gaze, it is a well-established marker of visual attention, particularly for identifying interaction partners and coarse attentional targets in context~\cite{uefa,Stiefelhagen-2002-8410,multiperson-gaze}.}}
Lastly, another temporal transformer
$\mathcal{E}_{\mathrm{post}}$ aggregates these interaction-aware
features over time:
\begin{equation*}
\mathbf{M} = \mathcal{E}_{\mathrm{pre}}(\mathbf{E}), \quad \mathbf{U} = \mathcal{E}_{\mathrm{post}}\left(\mathcal{C}(\mathbf{M},\mathbf{P},\mathbf{H})\right).
\end{equation*}
Here, $\mathbf{E} = \{\mathbf{e}_{\tau}^{i}\}_{i=1,\tau=1}^{N,T}$ is the motion embeddings,
$\mathbf{P}$ is the subject trajectories, and
$\mathbf{H}$ collects observed head-facing directions.
For each subject, we construct decoder memory $\mathbf{Z}^{i}$
by temporally pooling features from $\mathbf{U}^{i}$ and
appending its last valid feature as an additional token.

\vspace*{-0.15in}
\paragraph{Attention-guided cross-subject interaction.} 
Subjects' motions depend on both nearby subjects and those they attend to. %
We model %
\KG{human attention using head-facing direction,} indicating whom subjects may perceive and respond to. This guides the model to identify behaviorally relevant dependencies even among many interacting subjects.

In detail, $\mathcal{C}$ encodes the motion features
$\mathbf{M}$ using a local branch that emphasizes spatial proximity, and a directional branch that emphasizes subjects aligned with the observer's attention direction. Let $\mathbf{q}^{i}\in\mathbb{R}^{2}$ and
$\mathbf{h}^{i}\in\mathbb{R}^{2}$ denote player $i$'s
horizontal root position and head-facing direction derived from SMPL~\cite{smpl}. We define the pairwise distance, human attention alignment, and
relative-position matrices
$\mathbf{D},\mathbf{A},\mathbf{R}\in\mathbb{R}^{N\times N}$
with entries
$\mathbf{D}_{ij}=\|\mathbf{q}^{j}-\mathbf{q}^{i}\|_{2}$,
$\mathbf{A}_{ij}=\operatorname{cossim}(\mathbf{h}^{i},
\mathbf{q}^{j}-\mathbf{q}^{i})$, and
$\mathbf{R}_{ij}=f_q(\mathbf{q}^{j}-\mathbf{q}^{i})$,
where $f_q$ is a linear projection. Next, the network attention weights for the local and directional branches are
\begin{equation*}
    \begin{aligned}
        \boldsymbol{\alpha}^{\mathrm{l}}
        &=
        \sigma\left(
            \mathbf{Q}_{\mathrm{l}}
            \mathbf{K}_{\mathrm{l}}^{\top}/\sqrt{d}
            + \mathbf{R}
            - \mathbf{D}^2/(2\ell^{2})
        \right),\\
        \boldsymbol{\alpha}^{\mathrm{p}}
        &=
        \sigma\left(
            \mathbf{Q}_{\mathrm{p}}
            \mathbf{K}_{\mathrm{p}}^{\top}/\sqrt{d}
            + \beta_{1}\mathbf{A}
            - \beta_{2}\mathbf{D}
        \right).
    \end{aligned}
    \label{eq:structured_attention}
\end{equation*}
Here, $\sigma$ denotes softmax over subjects, and
$\mathbf{D}^2$ denotes elementwise squaring.
$\mathbf{Q}_{b},\mathbf{K}_{b}\in\mathbb{R}^{N\times d}$
are obtained through separate learned projections for
$b\in\{\mathrm{l},\mathrm{p}\}$.
We omit attention-head indices for clarity.
$\ell$, $\beta_{1}$, and $\beta_{2}$ are positive
learnable parameters. Each branch aggregates its value features using the corresponding
attention weights as $\mathbf{C}^{b}=\boldsymbol{\alpha}^{b}\mathbf{V}_{b}$, 
where $\mathbf{V}_{b}$ is obtained through separate learned
projections of the subjects' motion features.
This yields the local context $\mathbf{c}^{\mathrm{l},i}$
and directional context $\mathbf{c}^{\mathrm{p},i}$.
We fuse these contexts with the subject's own motion feature:
\begin{equation*}
    \overline{\mathbf{m}}^{i}
    =
    \operatorname{LN}\left(
        \mathbf{m}^{i}
        +
        f_{\mathrm{s}}\left(
            \mathbf{m}^{i}
            \,\Vert\,
            \mathbf{c}^{\mathrm{l},i}
            \,\Vert\,
            \mathbf{c}^{\mathrm{p},i}
        \right)
    \right).
    \label{eq:context_fusion}
\end{equation*}
where $f_{\mathrm{s}}$ is the linear projection, and $\operatorname{LN}$ denotes layer normalization.
The fused feature captures the subject’s own motion together with interactions informed by spatial proximity and human attention cues.

\vspace*{-0.15in}
\paragraph{Decoding future motion.}
We generate future motions autoregressively.
For each subject and at step $t$, we project and fuse $\hat{\mathbf{s}}^{i}_{t}$ and
$\Delta\hat{\mathbf{s}}^{i}_{t}$ into a decoder token.
We append this token to the generated token sequence
$\mathbf{G}^{i}$ and add temporal positional encodings. The decoder $\mathcal{D}_{\mathrm{s}}$ applies temporal self-attention to $\mathbf{G}^{i}$ and cross-attention to the memory $\mathbf{Z}^{i}$:
\begin{equation*}
    \mathbf{K}^{i}
    = \mathcal{D}_{\mathrm{s}}\left(
        \mathbf{G}^{i}, \mathbf{Z}^{i}
    \right).
\end{equation*}
Next, $\mathbf{K}$ passes through a attention-guided module $\mathcal{D}_{\mathrm{c}}$ to exchange information among subjects,
followed by a CVAE~\cite{cvae} and a MLP $\mathcal{D}_{\mathrm{R}}$ to predict the next frame.

\begin{equation*}
    \Delta \hat{s}_{t+1}
    = \mathcal{D_R}(CVAE(\mathcal{D}_{\mathrm{c}}\left(
        K
    \right))).
\end{equation*}

This decoding sequence mirrors an observe--interact--act process
in which subjects draw past observations, selectively attend
to others, and predict their next actions.

\vspace*{-0.15in}
\paragraph{Action-conditioned \KG{reaction prediction.}}
We learn $\mathcal{F}_s$ by prompting $\mathcal{F}$ with a chosen subject $p$. At each decoding step, we replace subject $p$’s predicted pose and translation $G^p$ with \JWnew{hypothetical motion $\tilde{G}^{p}$} before constructing subsequent decoder tokens and interaction geometry. This enables action-conditioned forecasting of the remaining subjects without additional training. In the experiment, we select the most attended subject $p = \arg\max_{j \in \{1,\ldots,N\}} \sum_{\tau=T-4}^{T} \sum_{i \neq j} \mathbf{A}_{ij}^{\tau}$ by aggregating human attention alignment. \JWnewer{See Supp. for selection rationale.}

\vspace*{-0.15in}
\paragraph{Training objectives.}
We supervise predicted pose parameters and root translations
with separate MSE losses, $\mathcal{L}_{\theta}$ and
$\mathcal{L}_{\mathrm{tr}}$, respectively.
Root translations are normalized by subtracting a common scene
center and dividing by fixed coordinate scales.
We additionally convert predicted and ground-truth poses into
3D joints using the shared shape parameter
$\boldsymbol{\beta}_{0}$ with SMPL~\cite{smpl}. The joint loss $\mathcal{L}_{\mathrm{joint}}$ measures the
MSE between their pelvis-relative joint positions.
All reconstruction losses are averaged over valid targets.
We regularize the CVAE~\cite{cvae} posterior toward its
conditional prior using KL divergence, accumulated across
decoder layers and rollout steps.
The overall objective is
\begin{equation*}
    \mathcal{L}
    =
    \lambda_{\theta}\mathcal{L}_{\theta}
    +
    \lambda_{\mathrm{tr}}\mathcal{L}_{\mathrm{tr}}
    +
    \lambda_{\mathrm{j}}\mathcal{L}_{\mathrm{joint}}
    +
    \lambda_{\mathrm{KL}}\mathcal{L}_{\mathrm{KL}},
\end{equation*}
\JWnew{where $(\lambda_{\theta}, \lambda_{\mathrm{tr}}, \lambda_{\mathrm{j}}, \lambda_{\mathrm{KL}})$ are the loss weights.}

\subsection{Downstream analyses}
\label{sec:downstream_analysis}
We introduce two analyses to assess the model's understanding of collaborative motion. 

\vspace*{-0.15in}
\paragraph{\KGnewer{Group style and coordination.}}
We analyze whether the model captures group-level patterns in basketball and group dance. \JWnew{For basketball, we examine whether the learned representations capture group-level skill patterns by training a linear probe on the frozen features to classify professional (NBA) versus collegiate (NCAA) play. %
We also test whether forecasts preserve these distinctive patterns.}
For each architecture, we train separate NBA and NCAA forecasters using 6 seconds to predict the next 2 seconds. A classifier identifies the league from latent-space differences between each model's forecast and the ground-truth future, \KG{essentially computing the likelihood for each cross-team skill style.} 
\JW{\JWnew{Inspired by prior work~\cite{gdance, scalabledance} in} group dance, we analyze whether forecasts reproduce ground-truth group dynamics using two measures: formation change accuracy, the percentage of subject pairs correctly classified as approaching, stable, or separating based on their pairwise distance changes; and movement direction similarity, the cosine similarity between predicted and ground-truth motion directions relative to the group center. See Supp.~for details.}

\vspace*{-0.15in}
\paragraph{\KGnewer{Relational roles.}} \JW{Team affiliation provides a concrete instance of relational roles, distinguishing potential collaborators from opponents. Although jersey appearance can reveal affiliation, identifying teams from motion alone tests whether a model captures behavioral cues about who acts together.}  We assess whether learned representations encode these relationships and forecasts preserve them. To evaluate representations, we linear probe each model's frozen features \JW{for pairwise player team prediction}. To evaluate forecasts, we train a pairwise team classifier on real-motion segments, apply it to models' forecasts, and use spectral clustering to partition players to two teams. \JWnew{We trained the model on pseudo team labels from GPT-4o~\cite{gpt4}. Both evaluations use only motion features without RGB input, and are evaluated on manually labeled test set. See Supp.}

\subsection{DreamTeam4D dataset}
\label{sec:data_pipeline}

\JWnew{We introduce a pipeline that reconstructs multi-person SMPL~\cite{smpl} motion in shared coordinates from monocular sport broadcasts to build \JWnewer{\emph{DreamTeam4D-dataset}}. To our knowledge, it is the first training-free pipeline for multi-person reconstruction from monocular sport broadcasts.}
\JWnew{Unlike existing reconstruction methods~\cite{slahmr, glamr} that do not follow court geometry, our pipeline uses sports-field cues to align motion in shared coordinates relative to goals, hoops, and court markings. We stabilize framewise landmark detections~\cite{rf-detr,broadcast2pitch} through point tracking with RoMa~\cite{roma} and SAM2~\cite{sam2}, and estimate image-to-field homographies. We track players with Deep-EIoU~\cite{deep-eiou}, reconstruct SMPL~\cite{smpl} motion with WHAM~\cite{wham}, and transform reconstructions into shared field coordinates using homographies. We filter unreliable reconstructions based on landmark stability, homography consistency, motion continuity, etc. Applied to basketball and soccer scenes~\cite{basket, multisports}, our pipeline yields $200+$ individual-hours of motion and $\sim8.5k$ sequences. \JWnewer{On WorldPose~\cite{worldpose}, our pipeline reduces reconstruction error by 52\% over GLAMR~\cite{glamr}, whose estimates serve as evaluation targets in prior work~\cite{motionX, m3gpt, genmo}, \KGnewer{ensuring the data is sound for quantitative evaluation.} See Supp.}}

\begin{table}[h]
    \centering
    \setlength{\tabcolsep}{3pt}
    \renewcommand{\arraystretch}{1.1}
    \resizebox{\columnwidth}{!}{%
    \begin{tabular}{lcrrl}
        \toprule
        \textbf{Dataset} & \textbf{Indiv.-hrs} &
        \textbf{Seq.} & \textbf{People} &
        \textbf{Domain} \\
        \midrule
        BASKET~\cite{basket}
        & 151.0 & 7,226 & 9.4 (10)
        & Basketball \\
        AIOZ-GDANCE~\cite{gdance}
        & 60.5 & 1,582 & 3.7 (7)
        & Group dance \\
        MultiSports~\cite{multisports}
        & 57.0 & 1,277 & 10.5 (20)
        & Basketball, soccer \\
        HiK~\cite{hik}
        & 22.0 & 4$^\dagger$ & 8.8 (16)
        & Resource sharing \\
        WorldPose~\cite{worldpose}
        & 13.4 & 89 & 19.5 (22)
        & Soccer \\
        Wusi~\cite{social-ch}
        & 3.3 & 318 & 5.0 (5)
        & Basketball drill \\
        \bottomrule
    \end{tabular}%
    }
    \vspace{-0.1in}
    \caption{
        \textbf{Dataset statistics}.
        Individual-hours sum valid subject motion durations.
        People: mean (max) subjects per scene.
        $^\dagger$Four continuous recordings sampled into 8-second windows.
    }
    \vspace{-0.2in}
    \label{tab:dataset_statistics}
\end{table}

\section{Experiment}
\JW{We describe the experimental setup, present quantitative and qualitative results, and show the analyses.}
\vspace*{-0.15in}
\JWnew{\paragraph{Datasets.} We evaluate on 6 datasets summarized in Table~\ref{tab:dataset_statistics}. We reconstruct motion from BASKET~\cite{basket}’s NBA/NCAA 8-second clips and MultiSports~\cite{multisports} (508 basketball and 769 soccer) using our pipeline in Sec.~\ref{sec:data_pipeline}. We use the provided pose reconstructions in WorldPose~\cite{worldpose}, Human-in-Kitchens (HiK)~\cite{hik},  Wusi~\cite{social-ch}, AIOZ-GDANCE~\cite{gdance}. For HiK, we retain active scenes with at least six people, and construct 8-second windows. For all datasets, we split the data at the video level to prevent overlap between splits. See Supp. for details. }
\begin{table*}[t]
    \footnotesize
    \centering
    \setlength{\tabcolsep}{3pt}
    \renewcommand{\arraystretch}{1.15}
    \resizebox{\textwidth}{!}{%
    \begin{tabular}{
        c
        L{2.3cm}
        *{3}{C{0.7cm}}|
        *{3}{C{0.7cm}}|
        *{3}{C{0.7cm}}|
        *{3}{C{0.7cm}}|
        *{3}{C{0.7cm}}|
        *{3}{C{0.7cm}}
    }
        \toprule
        & \multirow{2}{*}{\textbf{Method}} &
        \multicolumn{3}{c|}{\textbf{Basket}~\cite{basket}} &
        \multicolumn{3}{c|}{\textbf{MultiSports}~\cite{multisports}} &
        \multicolumn{3}{c|}{\textbf{WorldPose}~\cite{worldpose}} &
        \multicolumn{3}{c|}{\textbf{GDance}~\cite{gdance}} &
        \multicolumn{3}{c|}{\textbf{HiK}~\cite{hik}} &
        \multicolumn{3}{c}{\textbf{Wusi}~\cite{social-ch}} \\
        \cmidrule(lr){3-5}
        \cmidrule(lr){6-8}
        \cmidrule(lr){9-11}
        \cmidrule(lr){12-14}
        \cmidrule(lr){15-17}
        \cmidrule(lr){18-20}
        & &
        WM$\downarrow$ & PA$\downarrow$ & ADE$\downarrow$ &
        WM$\downarrow$ & PA$\downarrow$ & ADE$\downarrow$ &
        WM$\downarrow$ & PA$\downarrow$ & ADE$\downarrow$ &
        WM$\downarrow$ & PA$\downarrow$ & ADE$\downarrow$ &
        WM$\downarrow$ & PA$\downarrow$ & ADE$\downarrow$ &
        WM$\downarrow$ & PA$\downarrow$ & ADE$\downarrow$ \\
        \midrule

        & SocialGen~\cite{socialgen}
        & 1261 & 100.5 & 1.23
        & 891 & 84.9 & 0.85
        & 2416 & 107.5 & 2.41
        & 253 & 119.3 & \underline{0.17}
        & 387 & 101.7 & 0.33
        & 472 & 111.5 & 0.39 \\
        & Traj2Pose~\cite{t2p}
        & 1247 & 83.3 & 1.22
        & 879 & \underline{59.4} & 0.85
        & 1784 & \textbf{67.7}$^\dagger$ & 1.77
        & 214 & 83.0 & \underline{0.17}
        & 403 & 59.5 & 0.38
        & 414 & 96.8 & 0.37 \\
        & MAGNet~\cite{magnet}
        & 1092 & 102.0 & 1.06
        & 923 & 76.9 & 0.89
        & \underline{1436} & 88.3 & \underline{1.42}
        & 248 & 105.2 & 0.19
        & 421 & 75.0 & 0.40
        & 542 & 112.3 & 0.47 \\
        & Social-CH~\cite{social-ch}
        & 1081 & 85.2 & 1.05
        & 767 & 60.1 & 0.74
        & 1465 & 71.6 & 1.45
        & 255 & 83.5 & 0.22
        & 302 & 62.0 & 0.28
        & \underline{294}$^\dagger$ & 87.7 & \underline{0.25}$^\dagger$ \\
        & EMPMP~\cite{empmp}
        & 1031 & 82.4 & 1.00
        & 814 & 60.7 & 0.79
        & 1566 & 71.5 & 1.55
        & 323 & \underline{79.7} & 0.30
        & 283 & \underline{56.9} & 0.26
        & 361 & 98.3 & 0.31 \\
        & ST-MoE~\cite{stmoe}
        & 1019 & 85.3 & 0.99
        & 792 & 63.1 & 0.76
        & 2742 & 102.1 & 2.73
        & 347 & 98.3 & 0.31
        & 277 & 58.8 & 0.26
        & 380 & 102.7 & 0.33 \\
        & SocialMamba~\cite{social-mamba}
        & N/A & N/A & 1.55
        & N/A & N/A & 1.09
        & N/A & N/A & 1.58
        & N/A & N/A & 0.28
        & N/A & N/A & 0.40
        & N/A & N/A & 0.69 \\
        \cmidrule{2-20}
        \rowcolor{gray!20}
        \cellcolor{white} & \textbf{Ours}
        & \textbf{888} & \textbf{79.1} & \textbf{0.86}
        & \textbf{722} & \textbf{58.6} & \textbf{0.69}
        & \textbf{1306} & 69.7 & \textbf{1.29}
        & \textbf{181} & \textbf{78.8} & \textbf{0.14}
        & \textbf{258} & \textbf{56.2} & \textbf{0.24}
        & \textbf{282} & \textbf{76.8} & \textbf{0.24} \\
        & \hspace{0.1cm} w/o directional att.
        & \underline{946} & \underline{80.8} & \underline{0.92}
        & 754 & 59.8 & 0.73
        & 1666 & 70.7 & 1.65
        & 185 & 83.1 & \textbf{0.14}
        & 303 & 62.3 & 0.28
        & 307 & 83.9 & 0.27 \\
        & \hspace{0.1cm} w/o local att.
        & 955 & 82.6 & 0.93
        & \underline{746} & 59.6 & \underline{0.72}
        & 1471 & \underline{68.0} & 1.46
        & \underline{183} & 83.4 & \textbf{0.14}
        & 291 & 63.2 & 0.27
        & 310 & \underline{83.6} & 0.27 \\
        \multirow{-11}{*}{\rotatebox{90}{\textbf{Group forecasting}}}
        & \hspace{0.1cm} w/o human att.
        & 998 & 82.6 & 0.97
        & 787 & 61.1 & 0.76
        & 1534 & 75.5 & 1.51
        & 189 & 84.0 & \textbf{0.14}
        & \underline{272} & 62.5 & \underline{0.25}
        & 311 & 86.1 & 0.27 \\

        \midrule
        & MAGNet~\cite{magnet}
        & 1265 & 105.7 & 1.23
        & 1343 & 98.8 & 1.31
        & 1668 & 95.7 & 1.66
        & 245 & 95.5 & 0.19
        & 398 & 77.2 & 0.37
        & 532 & 113.2 & 0.47 \\
        & SocialGen~\cite{socialgen}
        & 1247 & 97.4 & 1.22
        & 1203 & 91.8 & 1.16
        & 1221 & 90.3 & 1.18
        & 270 & 114 & 0.19
        & 383 & 107.3 & 0.33
        & 452 & 107.0 & 0.38 \\
        \rowcolor{gray!20}
                \cellcolor{white} & \textbf{Ours}
        & \textbf{906} & 82.8 & \textbf{0.88}
        & \textbf{859} & \textbf{74.7} & \textbf{0.82}
        & \textbf{788} & \underline{67.7} & \textbf{0.77}
        & \textbf{185} & \textbf{78.3} & \textbf{0.14}
        & \textbf{242} & \textbf{56.1} & \textbf{0.22}
        & \textbf{274} & \textbf{76.6} & \textbf{0.24} \\
        & \hspace{0.1cm} w/o directional att.
        & 934 & \textbf{79.6} & \underline{0.91}
        & \underline{868} & 75.9 & \underline{0.84}
        & 1142 & 68.2 & 1.13
        & 199 & \underline{82.8} & \underline{0.15}
        & 301 & 62.0 & 0.28
        & 312 & 85.2 & 0.27 \\
        & \hspace{0.1cm} w/o local att.
        & \underline{932} & \underline{81.2} & \underline{0.91}
        & 869 & \underline{75.5} & \underline{0.84}
        & 956 & \textbf{65.5} & 0.94
        & \underline{198} & \underline{82.8} & \underline{0.15}
        & 291 & 62.9 & 0.27
        & 311 & 84.6 & 0.27 \\
        \multirow{-6}{*}{\rotatebox{90}{\shortstack{
            \textbf{Action-conditioned}\\
            \textbf{reactions}
        }}}
        & \hspace{0.1cm} w/o human att.
        & 957 & 85.0 & 0.93
        & 900 & 76.5 & 0.87
        & \underline{872} & 68.4 & \underline{0.85}
        & 205 & 84.7 & 0.16
        & \underline{245} & \underline{58.4} & \underline{0.22}
        & \underline{296} & \underline{81.3} & \underline{0.26} \\

        \bottomrule
    \end{tabular}%
    }
    \vspace{-0.1in}
    \caption{
        \textbf{Multi-person motion forecasting results.}
        We evaluate group forecasting and action-conditioned
        reaction forecasting.
        \JWnew{Improvements are significant in 141/144 baseline comparisons
        ($p<0.05$; test details in supplementary).
        $\dagger$ denotes nonsignificant comparisons.} WM: WMPJPE (mm); PA: PA-MPJPE (mm);
        ADE(m).
        \textbf{Bold} and \underline{underline} indicate the best and
        second-best values in each section. \KG{Only MAGNet and SocialGen support the reaction prediction setting, hence fewer rows for that block.}%
    }
    \label{tab:motion_forecasting}
    \vspace{-0.17in}
\end{table*}

\vspace*{-0.15in}
\paragraph{Baselines.} \JW{We compare with state-of-the-art methods in motion forecasting~\cite{empmp, t2p, stmoe, social-ch}, multi-person interaction generation~\cite{socialgen, magnet}, and trajectory prediction~\cite{social-mamba} in crowd navigation, social, dance, and sports. These methods support variable numbers of subjects and can be directly evaluated on diverse multi-person scenes.} %
\begin{itemize}
    \item \textbf{Traj2Pose~\cite{t2p}, EMPMP~\cite{empmp}, ST-MoE~\cite{stmoe}}: These methods model spatial and temporal dependencies between subjects. Traj2Pose decouples trajectory and pose modeling, EMPMP combines individual temporal encoding with cross-subject spatial interactions, and ST-MoE adaptively combines four Mamba~\cite{mamba}-based experts capturing different spatial and temporal dependencies.
    \item \textbf{Social-CH~\cite{social-ch}}: The method forecasts motion through recursively conditioning each subject's predictions on others' predicted actions. It is trained by combining behavioral cloning and adversarial imitation learning.
    \item \textbf{MAGNet~\cite{magnet}}: The method generates multi-person motion with a diffusion forcing transformer to select motion tokens. We set the window to 200 frames and use the joint prediction sampling strategy for the last 50 frames. To account for its stochastic nature, we generate five predictions per input and select the closest to the ground truth. 
    \item \textbf{SocialGen~\cite{socialgen}}: The method discretizes motion and spatial relation into tokens then feeds the observation to an LLM~\cite{t5} to predict future tokens.
    \item \textbf{SocialMamba~\cite{social-mamba}}: The state-of-the-art 2D point-based forecasting model on the NBA trajectory benchmark~\cite{nba}. 
\end{itemize}

\JW{
We adapt full-body baselines to use the same observed motion histories and prediction horizon, and train them from scratch using the same training protocol as our model. Since SocialMamba~\cite{social-mamba} predicts only player positions, we evaluate it on trajectory metrics.} For our model, we use the mean of the CVAE prior for a single deterministic inference. We evaluate three ablated variants where \emph{w/o human att.} replaces \KG{our human} attention-guided module with standard self-attention. \JW{For action-conditioned \KG{reaction} forecasting, MAGNet~\cite{magnet} supports this conditional generation via its partner prediction sampling. We retrain SocialGen~\cite{socialgen} by adding the prompted player to its observation. The remaining baselines do not directly support this setting.} 

\noindent\textbf{Implementation.} We forecast $t=50$ frames from $T=150$ observed frames at 25 fps. For team sports, we normalize subject translations by court dimensions and horizontally flip the court with probability $0.5$ during training. $\mathcal{E}_{\mathrm{pre}}$ and $\mathcal{E}_{\mathrm{post}}$ have 3 and 4 layers, respectively, with hidden size 512. We temporally pool $U$ with stride 4. The decoder uses a 32-dim CVAE~\cite{cvae} latent space. All attention modules have 8 heads. We initialize $(\ell,\beta_1,\beta_2)=(1.0,1.0,0.1)$ and train the model for 30 epochs on MultiSports~\cite{multisports}, WorldPose~\cite{worldpose}, \JW{AIOZ-GDANCE~\cite{gdance}, and Human-in-Kitchen~\cite{hik}}, and 60 epochs on BASKET~\cite{basket} and Wusi~\cite{social-ch}, using AdamW with batch size 8 and cosine learning-rate decay from $10^{-4}$ to $10^{-5}$. Loss weights are $\lambda_{\theta}=\lambda_{\mathrm{j}}=1$, $\lambda_{\mathrm{tr}}=10$, and $\lambda_{\mathrm{KL}}=10^{-3}$. For each dataset, we obtain the shared shape parameter $\boldsymbol{\beta}_0$ by averaging the SMPL~\cite{smpl} shape parameters across subjects. 
All models are trained on 8 NVIDIA Quadro RTX 6000 GPUs. %

\noindent\textbf{Metrics.} \JWnewer{We report world mean per-joint position error (WMPJPE) without alignment}, which jointly reflects the motion and trajectory accuracy. To separately assess pose and trajectories, we report Procrustes-aligned MPJPE (PA-MPJPE) for pose, and average displacement error (ADE) for trajectories, following~\cite{social-mamba}. In reaction forecasting, the prompted subject is excluded from the evaluation. \JWnew{\KGnewer{Due to space limits,} we report MPJPE and final displacement error in Supp.; \KGnewer{trends are similar.}} %

\begin{figure*}[t]
    \centering
    \includegraphics[width=\textwidth]
        {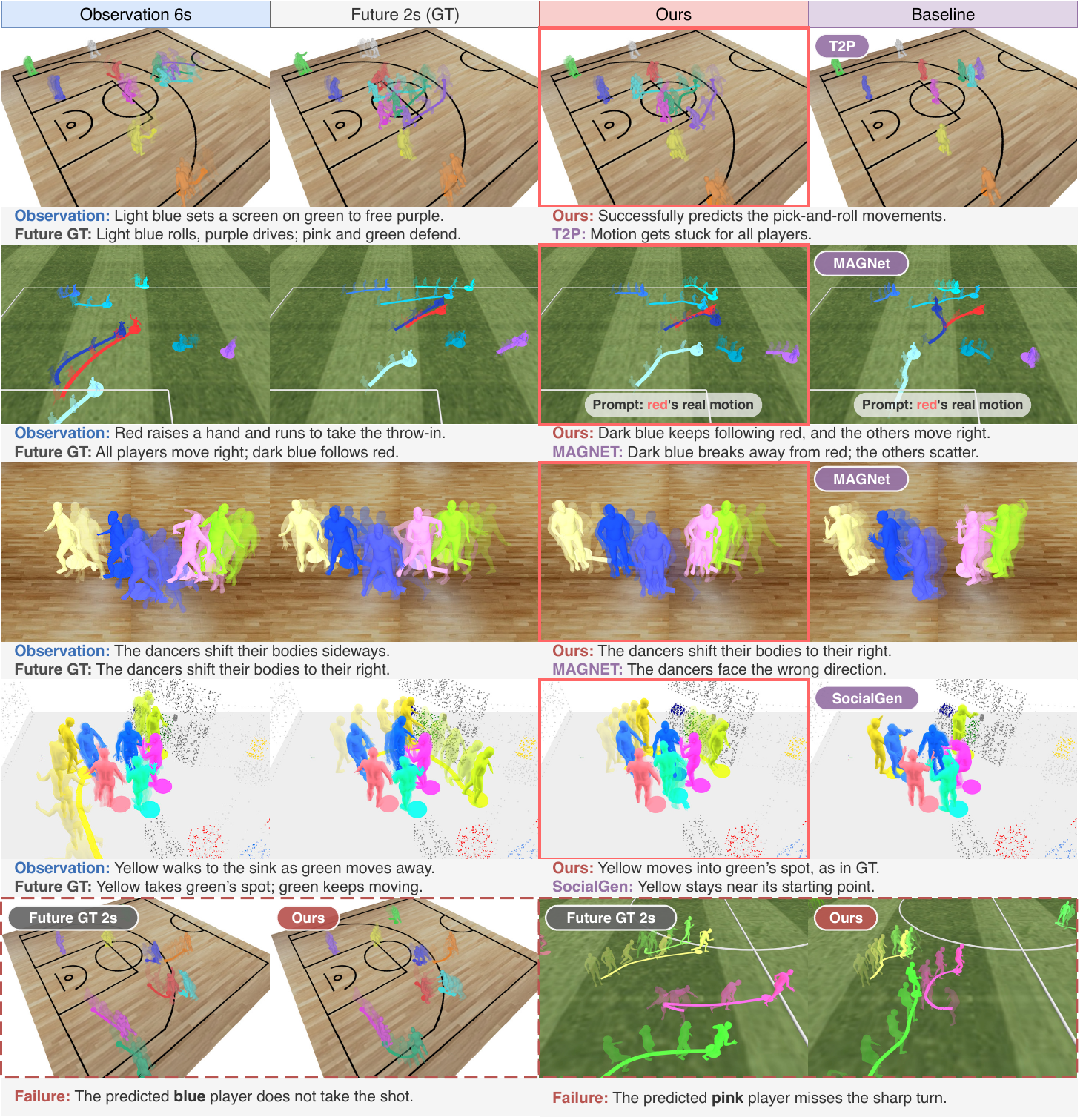}
    \vspace{-0.25in}
    \caption{
        \textbf{Qualitative results for collaborative motion forecasting.}
        Across \KGnewer{multiple} domains, our model forecasts trajectories and body poses that more closely match the ground truth than prior methods, capturing movements such as running and dribbling.
        The last row presents two failure cases that highlight the challenges of anticipating individual decisions. The kitchen objects in the forth row are shown for visualization but not used by the model.   \KG{See video in Supp \KGnewer{for clearest visualization}.}
    }
    \vspace{-0.15in}
    \label{fig:qualitative}
\end{figure*}

\begin{figure*}[t]
    \centering
    \includegraphics[width=\textwidth]
        {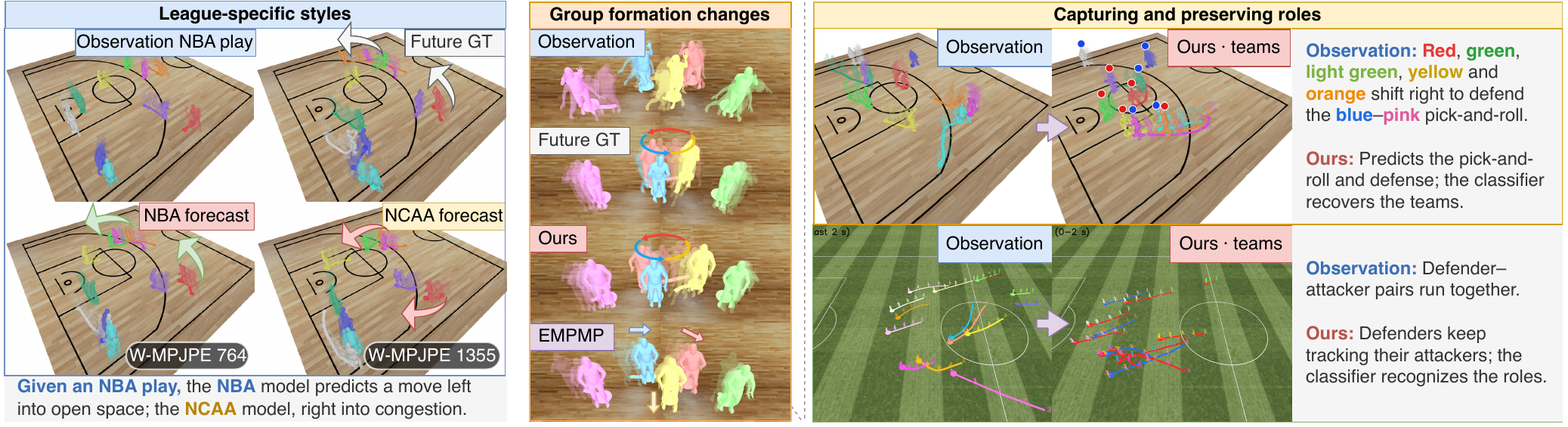}
    \vspace{-0.25in}
    \caption{
        \textbf{Left: Basketball style classification.}
        Given the same observed play, NBA-trained and NCAA-trained forecasters predict different continuations, illustrating league-specific motion patterns. %
    \KG{Our model picks up on these distinctions in playing style, as seen in the league classification results (Fig.\ref{fig:analysis}).}
        \textbf{Middle: Group dance form prediction.} Our model successfully predicts the coordinated changes of group form. 
        \textbf{Right: Team relationship prediction.}
        We visualize team assignments inferred from forecasted motion, showing how forecasts preserve cues associated with team relationships, \KG{i.e., higher order signals of cooperation vs.~competition}.   \KG{See video in Supp. }
    }
     \vspace{-0.2in}
    \label{fig:qualitative_analysis}
\end{figure*}

\vspace*{-0.15in}
\paragraph{Results.}
Table~\ref{tab:motion_forecasting} (top) reports forecasting results on \KG{six} datasets across \JWnew{3} domains. Our method achieves the lowest WMPJPE and ADE on all \KG{six} datasets with average relative reductions of 9\% and 9.7\%, respectively. In particular, interaction generation methods (MAGNet~\cite{magnet} and SocialGen~\cite{socialgen}) consistently exhibit higher PA-MPJPE and fail to capture collaborative pose dependencies. Forecasting methods (ST-MoE~\cite{stmoe}, EMPMP~\cite{empmp}, and Traj2Pose~\cite{t2p}) achieve better pose accuracy but higher trajectory errors, suggesting limitations in learning motion in large group. Social-Mamba~\cite{social-mamba} also exhibits high errors, suggesting that trajectory information alone is insufficient.

Table~\ref{tab:motion_forecasting} (bottom) reports action-conditioned \KG{reaction} prediction results.  Our model consistently outperforms MAGNet~\cite{magnet} and SocialGen~\cite{socialgen}, reducing WMPJPE by average 32\% relatively. These highlight our model’s ability to predict others’ reactions by capturing motion dependencies with the prompted subject.

Notably, incorporating human attention reduces WMPJPE by an average of 8.8\% for group forecasting and 6.3\% for reactions compared with unguided self-attention, and consistently improves all three metrics. \JWnew{Our model also reduces group forecasting WMPJPE by 22.8\% on average relative to models that incorporate spatial proximity (EMPMP~\cite{empmp}, Traj2Pose~\cite{t2p}) \JWnewer{and by 9.5\% relative to \emph{w/o directional att.}} These results show the value of modeling whom subjects are observing, \KGnewer{not just who is close by}.}

Fig.~\ref{fig:qualitative} presents qualitative results. In row 1, our model observes the start of a pick-and-roll between the cyan and the purple players, and predicts continuation along with the surrounding defensive responses, illustrating its ability to capture coordinated strategies and role-dependent movements. Row 2 shows reaction forecasting conditioned on the red player, where our model predicts nearby players moving to defend or support. Interestingly, even without explicit ball input, the observed motion implicitly shows ball possession (top player throws the ball in row 2), and our model anticipates ball-dribbling (row 1). In contrast, baselines often produce stalled motion (row 1,4) or varied movements that deviate from the ground truth (row 2,3). Lastly, two failure cases highlight our model’s limitations in forecasting individual decisions, such as taking a contested shot or abrupt direction change. \KG{See Supp.~for video examples.}

\begin{figure}[t]
    \centering
    \includegraphics[width=\linewidth]{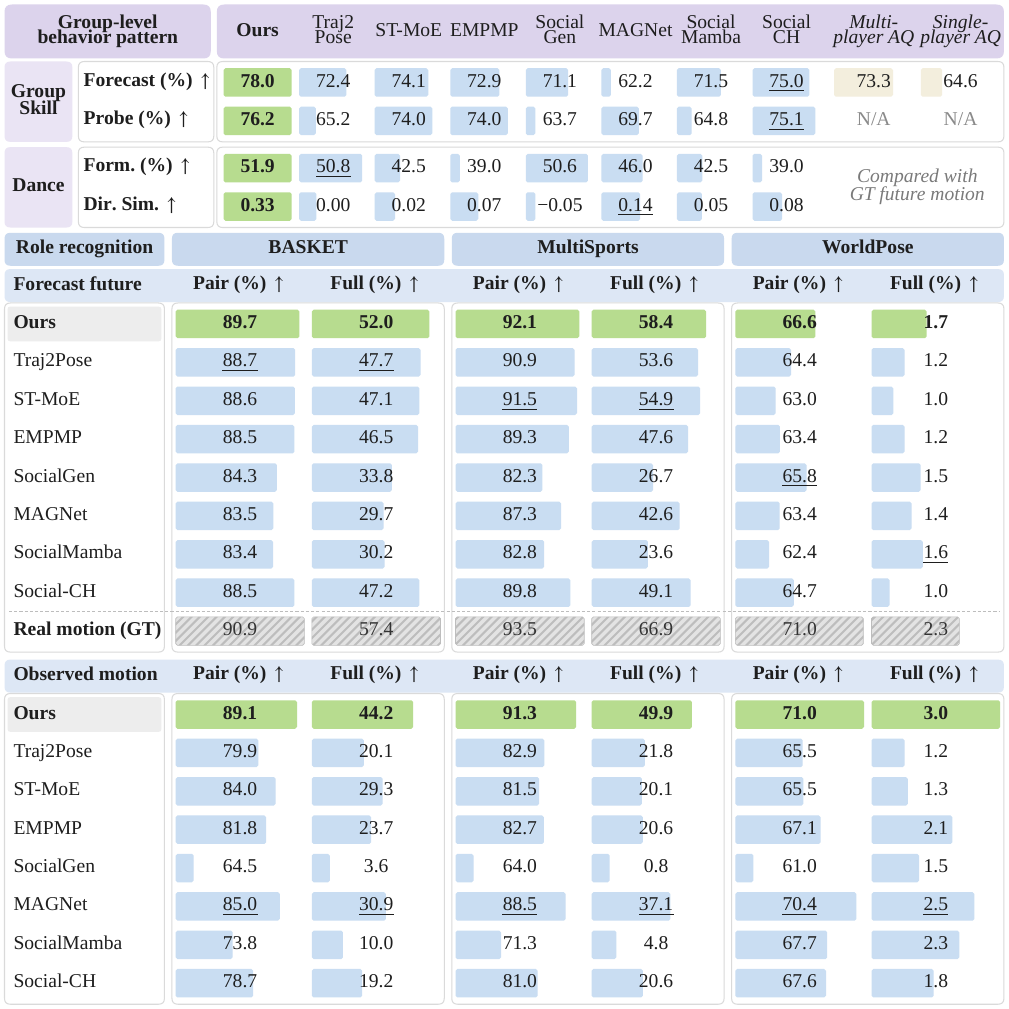}
    \vspace{-0.25in}
    \caption{
    \textbf{Downstream analyses} \KGnewer{(cf.~Sec.~\ref{sec:downstream_analysis}).}
    Our model best distinguishes group skill and captures dance formations (top), with the highest team assignment and probing accuracies (bottom).}
    \label{fig:analysis}
    \vspace{-0.2in}
\end{figure}

\vspace{0.05in}
\noindent\textbf{Analysis 1: Do forecasts capture 
\KGnewer{group style and coordination?} %
} \JWnew{In Fig.~\ref{fig:analysis}, our model achieves the highest group skill pattern classification accuracy (NBA vs.~NCAA) in both linear probing and forecast-output analysis, and the highest dance formation change accuracy and movement direction similarity \KGnewer{(cf.~Sec.~\ref{sec:downstream_analysis})}, showing our model's strength for forecasting evolving spatial relationships. For basketball, it also surpasses \textbf{Single-player Action Quality (AQ)} (league prediction from individual motion) and \textbf{Multi-player AQ} (a transformer classifier using the full 8-second group motion). Fig.~\ref{fig:qualitative_analysis} (left) illustrates these league-specific expectations. Given an NBA play, the NBA-trained model correctly predicts movement left into open space, whereas the NCAA-trained model predicts movement right into congestion. For group dance, our method successfully anticipates a clockwise formation rotation. These results show that our representations and forecasts capture distinctive group styles and coordination beyond motion accuracy.}

\vspace{0.05in}
\noindent\textbf{Analysis 2: Does the model capture \KGnewer{roles and} team relationships?}
We report pairwise and full-clip accuracy, with the latter requiring every team assignment to be correct in Fig.~\ref{fig:analysis}. Our method achieves the highest accuracies across all three team sport datasets in both the linear-probing and forecast evaluations.  \JW{Qualitative examples (Fig.~\ref{fig:qualitative_analysis} right) illustrate that our model learns strategic movements, such as providing defensive support or creating offensive opportunities, that help identify team relationships. These results indicate that our model captures motion cues associated with team relationships and preserves them in its forecasts.}

\section{Conclusion}
We explore multi-person motion understanding in collaborative scenes through forecasting. Our method jointly models pose, trajectory, and \KG{human attention} to predict evolving interactions among people. \JWnew{Across 6 datasets spanning 3 domains},  it achieves superior forecasting accuracy, and downstream analyses show that its forecasts %
\KG{discover} league-specific styles and team relationships. Our work provides a foundation for studying \KG{cross-domain} collective behavior. \JWnewer{In the future, we plan to explore long-horizon collaboration and richer role dynamics.}

\section*{LLM Usage Statement}
\noindent\textbf{Ideation.}
The research idea is developed without LLM assistance.

\noindent\textbf{Related Work.}
We first explored related work manually, then used ChatGPT to identify potentially missing references.

\noindent\textbf{Code and Experiments.}
We developed the initial experimental setup and data pipeline ourselves with assistance from ChatGPT. We subsequently used Codex and Claude to extend the experiments and analyses.

\noindent\textbf{Figures.}
We manually created initial concept figures in draw.io or PowerPoint and collected source images. We then used Claude to arrange these visual elements in draw.io or PowerPoint, followed by manual edits to the resulting files. All qualitative results and human pose figures were selected manually without LLM assistance and were not edited or modified by any VLM.

\noindent\textbf{Writing.}
We used ChatGPT to assist with writing and editing through an iterative process: for each section, we drafted the text ourselves, used ChatGPT to correct grammar and polish phrasing, and then made the final edits ourselves.

\section*{Disclosure Statement}
The University of Texas at Austin independently selected the datasets and models used in this work. Amazon did not direct their use or download, store, access, run, or process any of them. No Amazon systems or infrastructure were used in this work.

{
    \small
    \bibliographystyle{ieeenat_fullname}
    \bibliography{main}
}

\clearpage
\appendix
\setcounter{page}{1}
\maketitlesupplementary

\section{Supplementary video}
We provide a supplementary video that shows the overview of the paper. It also shows qualitative examples of our predictions and analyses.

\section{Additional metrics and significance}
Table~\ref{tab:motion_forecasting} reports results for group and reaction forecasting across three metrics. Here, we report MPJPE for pose accuracy and final displacement error (FDE) for trajectory accuracy, along with runtime and model size. We also discuss why we choose the most attended subject as the prompt in the reaction forecasting experiment. Next, we detail our significance tests. Lastly, we report our model’s performance under stochastic prediction.

\paragraph{Additional metrics.}
Table~\ref{tab:mpjpe_fde} reports MPJPE and FDE for the models evaluated in Table~\ref{tab:motion_forecasting}. Averaged across six datasets, our method reduces MPJPE by 2.9\% for group forecasting and 26.4\% for action-conditioned reaction forecasting relative to the strongest baseline on each dataset, consistent with the trend in the main table. In Table~\ref{tab:supp_runtime}, we also report the model size and run time to inference scenes that contain
10 players, with 150 observed and 50 forecast frames. We time one forecast per scene, including one DDIM sample for MAGNet~\cite{magnet}.

\begin{table*}[t]
    \centering
    \footnotesize
    \setlength{\tabcolsep}{3pt}
    \renewcommand{\arraystretch}{1.15}
    \resizebox{\textwidth}{!}{%
    \begin{tabular}{
        c
        L{2.3cm}
        *{2}{C{0.9cm}}|
        *{2}{C{0.9cm}}|
        *{2}{C{0.9cm}}|
        *{2}{C{0.9cm}}|
        *{2}{C{0.9cm}}|
        *{2}{C{0.9cm}}
    }
        \toprule
        & \multirow{2}{*}{\textbf{Method}}
        & \multicolumn{2}{c|}{\textbf{Basket}~\cite{basket}}
        & \multicolumn{2}{c|}{\textbf{MultiSports}~\cite{multisports}}
        & \multicolumn{2}{c|}{\textbf{WorldPose}~\cite{worldpose}}
        & \multicolumn{2}{c|}{\textbf{GDance}~\cite{gdance}}
        & \multicolumn{2}{c|}{\textbf{HiK}~\cite{hik}}
        & \multicolumn{2}{c}{\textbf{Wusi}~\cite{social-ch}} \\
        \cmidrule(lr){3-4}
        \cmidrule(lr){5-6}
        \cmidrule(lr){7-8}
        \cmidrule(lr){9-10}
        \cmidrule(lr){11-12}
        \cmidrule(lr){13-14}
        & &
        MPJPE$\downarrow$ & FDE$\downarrow$ &
        MPJPE$\downarrow$ & FDE$\downarrow$ &
        MPJPE$\downarrow$ & FDE$\downarrow$ &
        MPJPE$\downarrow$ & FDE$\downarrow$ &
        MPJPE$\downarrow$ & FDE$\downarrow$ &
        MPJPE$\downarrow$ & FDE$\downarrow$ \\
        \midrule

        & SocialGen~\cite{socialgen}
        & 208.4 & 2.22 & 192.1 & 1.41 & 183.5 & 4.59
        & 170.9 & 0.26 & 152.4 & 0.60 & 182.9 & 0.62 \\
        & Traj2Pose~\cite{t2p}
        & 168.5 & 2.20 & 136.6 & 1.39 & \textbf{118.4} & 3.32
        & 120.7 & 0.25 & \underline{102.1} & 0.59 & 137.9 & 0.59 \\
        & MAGNet~\cite{magnet}
        & 220.1 & 1.83 & 183.3 & 1.35 & 149.9 & \textbf{2.44}
        & 157.6 & 0.26 & 138.7 & 0.58 & 203.7 & 0.66 \\
        & Social-CH~\cite{social-ch}
        & 172.7 & 1.92 & 136.5 & 1.21 & 128.8 & 2.79
        & 120.2 & 0.34 & 106.2 & 0.52 & 126.8 & 0.49 \\
        & EMPMP~\cite{empmp}
        & 169.2 & 1.82 & 138.5 & 1.24 & 125.3 & 2.69
        & \underline{116.5} & 0.34 & \textbf{100.2} & 0.47 & 145.2 & 0.55 \\
        & ST-MoE~\cite{stmoe}
        & 172.2 & 1.82 & 140.1 & 1.24 & 215.2 & 4.77
        & 144.7 & 0.40 & 102.7 & \underline{0.46} & 167.6 & 0.57 \\
        & SocialMamba~\cite{social-mamba}
        & N/A & 2.41 & N/A & 1.61 & N/A & 3.08
        & N/A & 0.31 & N/A & \underline{0.46} & N/A & 1.24 \\
        \cmidrule{2-14}
        \rowcolor{gray!20}
        \cellcolor{white} & \textbf{Ours}
        & \textbf{160.7} & \textbf{1.64} & \textbf{133.2} & \textbf{1.14}
        & 119.5 & \underline{2.62} & \textbf{113.2} & \underline{0.22}
        & \textbf{100.2} & \textbf{0.44} & \textbf{116.2} & \textbf{0.47} \\
        & \hspace{0.1cm} w/o directional att.
        & 163.5 & \underline{1.71} & 135.8 & \underline{1.16}
        & \underline{119.0} & 2.93 & 120.0 & \textbf{0.21}
        & 108.9 & 0.50 & \underline{121.6} & \underline{0.48} \\
        & \hspace{0.1cm} w/o local att.
        & \underline{163.1} & 1.73 & \underline{135.5} & \underline{1.16}
        & 119.5 & 2.76 & 121.0 & \textbf{0.21}
        & 107.8 & 0.48 & 122.6 & \underline{0.48} \\
        \multirow{-11}{*}{\rotatebox{90}{\textbf{Group forecasting}}}
        & \hspace{0.1cm} w/o human att.
        & 170.5 & 1.81 & 141.1 & 1.22 & 137.6 & 3.03
        & 120.9 & \underline{0.22} & 108.7 & \underline{0.46} & 126.8 & 0.49 \\
        \midrule

        & MAGNet~\cite{magnet}
        & 223.2 & 2.10 & 208.5 & 1.92 & 158.5 & 2.62
        & 147.3 & 0.27 & 139.3 & 0.58 & 197.5 & 0.65 \\
        & SocialGen~\cite{socialgen}
        & 204.9 & 2.20 & 214.1 & 2.04 & 172.1 & 2.77
        & 173.4 & 0.29 & 160.0 & 0.60 & 173.1 & 0.61 \\
        \rowcolor{gray!20}
        \cellcolor{white} & \textbf{Ours}
        & 166.0 & 1.76 & \textbf{163.0} & \textbf{1.48}
        & \textbf{110.6} & \textbf{1.76} & \textbf{114.8} & \textbf{0.23}
        & \textbf{97.3} & \textbf{0.42} & \textbf{112.5} & \textbf{0.46} \\
        & \hspace{0.1cm} w/o directional att.
        & \textbf{162.3} & \underline{1.75} & \underline{163.9} & 1.53
        & 112.0 & 2.06 & \underline{123.5} & \underline{0.24}
        & 107.9 & 0.51 & 123.3 & 0.50 \\
        & \hspace{0.1cm} w/o local att.
        & \underline{162.4} & \textbf{1.73} & \underline{163.9} & 1.55
        & \underline{111.9} & 1.91 & 124.4 & 0.25
        & 106.6 & 0.49 & 123.5 & 0.49 \\
        \multirow{-6}{*}{\rotatebox{90}{%
            \shortstack{\textbf{Action-conditioned}\\\textbf{reactions}}}}
        & \hspace{0.1cm} w/o human att.
        & 178.2 & 1.82 & 166.1 & \underline{1.51}
        & 117.7 & \underline{1.90} & 126.3 & 0.25
        & \underline{100.2} & \underline{0.43} & \underline{119.0} & \underline{0.48} \\
        \bottomrule
    \end{tabular}%
    }
    \caption{%
        \textbf{MPJPE and FDE performance.}
        MPJPE measures root-relative joint error (mm), and FDE measures root
        displacement error at the last future frame (m).
        \textbf{Bold} and \underline{underline} indicate the lowest and
        second-lowest distinct values in each column within each section.
        Tied values share the same formatting.%
    }
    \label{tab:mpjpe_fde}
\end{table*}

\begin{table}[t]
    \centering
    \footnotesize
    \setlength{\tabcolsep}{5pt}
    \renewcommand{\arraystretch}{1.1}
    \begin{tabular}{@{}lrr@{}}
        \toprule
        \textbf{Method} & \textbf{Model size} & \textbf{Runtime} \\
                        & (MB)               & (ms/scene)       \\
        \midrule
        SocialGen~\cite{socialgen}       & 323 & $1175.3 \pm 29.9$ \\
        MAGNet~\cite{magnet}             & 180 & $2016.7 \pm 9.8$  \\
        Social-CH~\cite{social-ch}       & 151 & $29.6 \pm 0.2$    \\
        EMPMP~\cite{empmp}               & 143 & $27.6 \pm 0.3$    \\
        Traj2Pose~\cite{t2p}             &  23 & $18.7 \pm 0.3$    \\
        ST-MoE~\cite{stmoe}              &  14 & $163.2 \pm 0.4$   \\
        SocialMamba~\cite{social-mamba}  &   7 & $9.4 \pm 0.3$     \\
        \midrule
        \rowcolor{gray!20}
        \textbf{Ours}                    & 225 & $569.8 \pm 2.9$   \\
        \bottomrule
    \end{tabular}
    \caption{\textbf{Model size and inference time.}
        Model size includes all FP32 parameters and buffers.
        Runtime is the mean $\pm$ standard deviation over 200 test scenes on one Quadro RTX~6000 at batch size~1. SocialMamba predicts trajectories only.}
    \label{tab:supp_runtime}
\end{table}

\begin{table*}[t]
    \footnotesize
    \centering
    \setlength{\tabcolsep}{3pt}
    \renewcommand{\arraystretch}{1.15}
    \resizebox{\textwidth}{!}{%
    \begin{tabular}{@{}l l *{3}{c}|*{3}{c}|*{3}{c}|*{3}{c}|*{3}{c}|*{3}{c}@{}}
        \toprule
        & \multirow{2}{*}{\textbf{Ours}} &
        \multicolumn{3}{c|}{\textbf{Basket}~\cite{basket}} &
        \multicolumn{3}{c|}{\textbf{MultiSports}~\cite{multisports}} &
        \multicolumn{3}{c|}{\textbf{WorldPose}~\cite{worldpose}} &
        \multicolumn{3}{c|}{\textbf{GDance}~\cite{gdance}} &
        \multicolumn{3}{c|}{\textbf{HiK}~\cite{hik}} &
        \multicolumn{3}{c}{\textbf{Wusi}~\cite{social-ch}} \\
        & & WM$\downarrow$ & PA$\downarrow$ & ADE$\downarrow$
          & WM$\downarrow$ & PA$\downarrow$ & ADE$\downarrow$
          & WM$\downarrow$ & PA$\downarrow$ & ADE$\downarrow$
          & WM$\downarrow$ & PA$\downarrow$ & ADE$\downarrow$
          & WM$\downarrow$ & PA$\downarrow$ & ADE$\downarrow$
          & WM$\downarrow$ & PA$\downarrow$ & ADE$\downarrow$ \\
        \midrule
        & Mean & 888 & 79.1 & 0.86 & 722 & 58.6 & 0.69 & 1306 & 69.7 & 1.29 & 181 & 78.8 & 0.14 & 258 & 56.2 & 0.24 & 282 & 76.8 & 0.24 \\
        \rowcolor{gray!20}
        \cellcolor{white}\multirow{-2}{*}{\scriptsize\bfseries
            \shortstack[l]{Group\\forecasting}}
        & Best-of-5 & 832 & 82.4 & 0.80 & 704 & 60.0 & 0.67 & 1279 & 70.7 & 1.26 & 167 & 81.4 & 0.12 & 218 & 55.6 & 0.19 & 266 & 77.2 & 0.23 \\
        \midrule
        & Mean & 906 & 82.8 & 0.88 & 859 & 74.7 & 0.82 & 788 & 67.7 & 0.77 & 185 & 78.3 & 0.14 & 242 & 56.1 & 0.22 & 274 & 76.6 & 0.24 \\
        \rowcolor{gray!20}
        \cellcolor{white}\multirow{-2}{*}{\scriptsize\bfseries
            \shortstack[l]{Action-conditioned\\reactions}}
        & Best-of-5 & 836 & 83.5 & 0.81 & 837 & 75.2 & 0.80 & 758 & 68.8 & 0.74 & 161 & 73.5 & 0.12 & 223 & 55.1 & 0.20 & 264 & 77.2 & 0.23 \\
        \bottomrule
    \end{tabular}%
    }
    \caption{
        \textbf{Best-of-5 forecasting.}
        Best-of-5: five rollouts per scene of a CVAE checkpoint; the rollout with the lowest scene W-MPJPE is kept and all metrics are calculated with that rollout. WM: W-MPJPE (mm); PA: PA-MPJPE (mm); ADE (m).
    }
    \label{tab:bestof5}
\end{table*}

\begin{figure}[t]
    \centering
    \includegraphics[width=\linewidth]{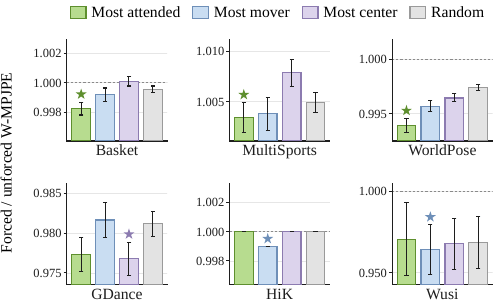}
    \vspace{-0.25in}
    \caption{\textbf{Prompted subject selection.} Prompting with the future motion of the most attended player yields the largest reduction in forecasting error for the remaining players relative to the unprompted prediction.} 
    \label{fig:key_selector}
\end{figure}

\paragraph{Prompted subject selection.}
We compare four strategies for selecting the prompted subject in reaction forecasting. \emph{Random} selects a subject uniformly at random. \emph{Most mover} selects the subject who moves the most during the observation period. \emph{Most center} selects the subject closest to the group center. \emph{Most attended} selects the subject who receives the most attention from others over the final five observed frames. As shown in Figure~\ref{fig:key_selector}, \emph{Most attended} yields the lowest prediction error overall, suggesting that this subject’s future motion provides the most informative cue for forecasting how others will move. We therefore use this strategy in our main experiments.

\paragraph{Statistical significance.}
For each baseline, we used a one-sided Wilcoxon signed-rank test on paired per-window errors to test whether our method achieved lower error. Across six datasets and three metrics (WMPJPE, PA-MPJPE, and ADE), improvements were significant in 105/108 group forecasting and 36/36 reaction forecasting comparisons (141/144 overall, unadjusted $p<0.05$). The three exceptions before correction were Traj2Pose~\cite{t2p} on WorldPose~\cite{worldpose} PA-MPJPE ($p=1.000$) and Social-CH~\cite{social-ch} on Wusi~\cite{social-ch} WMPJPE ($p=0.093$) and ADE ($p=0.165$). 

\paragraph{Best-of-5 prediction.}
In Table~\ref{tab:motion_forecasting}, we show the deterministic forecasts of our model obtained by using the mean of the CVAE's conditional latent distribution at each frame. In Table~\ref{tab:bestof5}, we report the stochastic performance of our model, where we sample five forecasts from the CVAE and select the one with the lowest WMPJPE relative to the ground-truth motion. We observe larger reductions in WMPJPE and ADE, along with a slight increase in PA-MPJPE.

\section{Data pipeline and quality}

\begin{figure}[t]
    \centering
    \includegraphics[width=\linewidth]{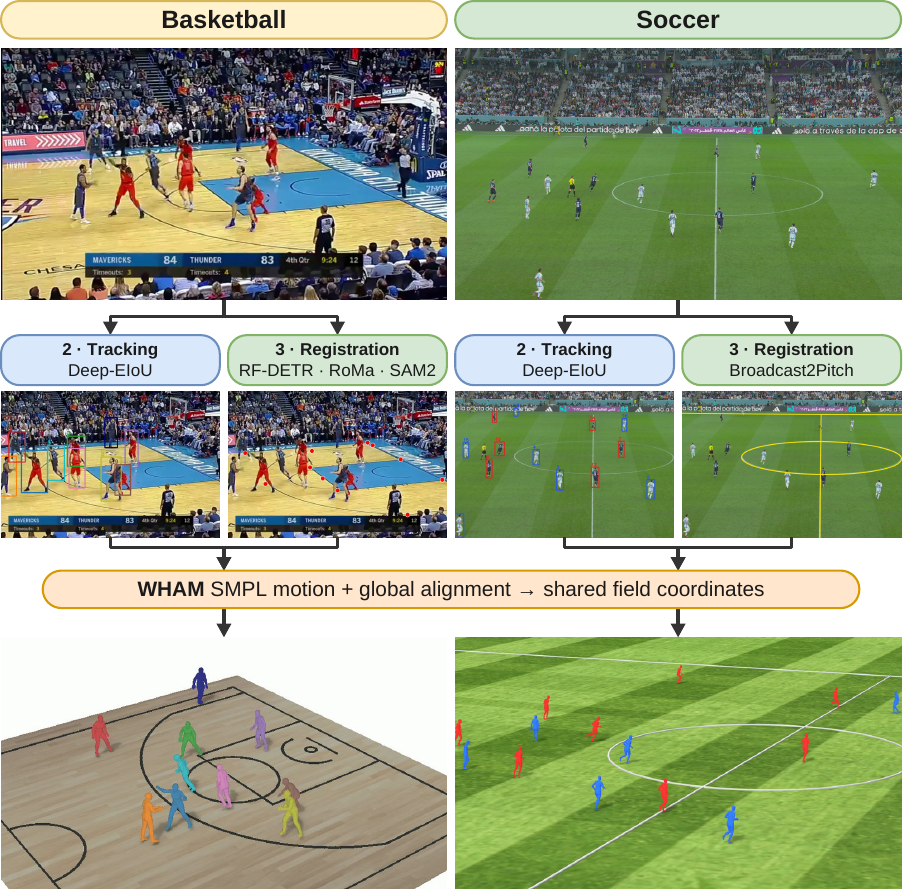}
    \caption{\textbf{Data pipeline.} We reconstruct multi-person motion in a shared court coordinate system by tracking players, registering the court, reconstructing each player’s motion, and globally aligning the reconstructions.} 
    \label{fig:data_pipeline}
\end{figure}

We introduce the DreamTeam4D-dataset pipeline in Sec.~\ref{sec:data_pipeline}. Here we detail how each step is conducted. The pipeline overview is provided in Figure~\ref{fig:data_pipeline}.

\paragraph{Field registration.}
Given a monocular broadcast video, we reconstruct all players in a shared
field coordinate system, with the surface in the $X$--$Z$ plane
and $Y$ pointing upward. For basketball, we detect court landmarks using RF-DETR~\cite{rf-detr} every
five frames, choose a reference frame with the highest confidence for each court side, and propagate the landmarks of the reference frame to other frames using RoMa~\cite{roma}. We use SAM2~\cite{sam2} player masks
to exclude occluded landmarks. For soccer, we detect pitch landmarks in each frame with Broadcast2Pitch~\cite{broadcast2pitch}.
These observations and the known field geometry establish a per-frame field-to-image homography $H_t$. For a field landmark $(X_k,Z_k)$ observed at pixel $(u_{k,t},v_{k,t})$, this satisfies
\begin{equation}
    [u_{k,t},v_{k,t},1]^\top \propto H_t[X_k,Z_k,1]^\top .
\end{equation}

\paragraph{Player tracking and reconstruction.}
We track players with Deep-EIoU~\cite{deep-eiou} and apply WHAM~\cite{wham}
to each track to recover individual SMPL~\cite{smpl} body pose and shape.
Let $\tilde{\mathbf b}_{i,t}$ denote the bottom center of player $i$'s
bounding box in the image. We map this point onto
the field as $(X_{i,t},Z_{i,t})=\pi(H_t^{-1}\tilde{\mathbf b}_{i,t})$,
where $\pi([a,b,c]^\top)=(a/c,b/c)$. We filter abrupt displacements,
interpolate gaps, and smooth each player's ground trajectory.

\paragraph{Global alignment.}
We approximate camera intrinsics $K$ using the image center as the principal point and the
image diagonal (in pixels) as the focal length. On the field plane $Y=0$,
\begin{equation}
    K^{-1}H_t \propto [\,\mathbf r_{X,t}\;\mathbf r_{Z,t}\;\mathbf t_t\,],
\end{equation}
where the columns represent the field's $X$ and $Z$ axes and origin in
camera coordinates. We recover the vertical axis from
$\mathbf r_{Z,t}\times\mathbf r_{X,t}$, orthonormalize the axes, and
transpose the rotation to obtain $R_{\mathrm{c}\to\mathrm{f},t}$.

For player $i$, we rotate WHAM's root orientation into the field frame
and combine the smoothed ground position with WHAM's global root height:
\begin{equation}
\begin{aligned}
    R^{\mathrm{field}}_{i,t}
    &= R_{\mathrm{c}\to\mathrm{f},t} R^{\mathrm{cam}}_{i,t}, \\
    \mathbf p^{\mathrm{field}}_{i,t}
    &= (X_{i,t}, Y^{\mathrm{WHAM}}_{i,t}, Z_{i,t})^\top .
\end{aligned}
\end{equation}
After smoothing root yaw while preserving tilt, we reconstruct each mesh
in the shared field frame using WHAM's local joint rotations and body shape.

\paragraph{Quality filtering.}
Different factors such as blurry motion, low resolution videos, occlusion, extreme camera angle and scene switches, etc., may cause artifacts to the reconstruction. We retain reconstructions that satisfy the following criteria:
\begin{itemize}
    \item \textbf{Translation.} Each player tracklet must have a detection that projects inside the court in more than 80\% of its frames. Any player's root must not move more than 0.5 m (95th percentile) between two consecutive frames.

    \item \textbf{Homography.} At least six detected court landmarks must be unoccluded, and their image positions must be free of abrupt
    frame-to-frame jumps.

    \item \textbf{Rotation.} At least 50\% of frames must have a valid root rotation, where the rotation matrix is approximately orthonormal with determinant near one, and the root up-axis lies
    within $80^\circ$ of vertical. We also require the frame-to-frame heading changes to be at most $120^\circ$ (95th percentile).

    \item \textbf{Coverage.} At least six players must each appear in at least 60\% of the sequence.
\end{itemize}

Overall the passing rate is 72.3\% (7,226/10,000) for Basket~\cite{basket}, 90.9\% (78,389/86,254) for MultiSports Basketball, and 69.9\% (255,544/365,474) for MultiSports Soccer. Soccer scenes have a lower passing rate due to the extreme camera movement and scene switches.

\paragraph{Reconstruction assessment on WorldPose.}
Table~\ref{tab:supp_recon} reports multi-person reconstruction performance on 200 non-overlapping 8\,s windows from WorldPose~\cite{worldpose} at 25\,fps, covering 2,771 player-windows scored by all three methods. All metrics are calculated following~\cite{worldpose}. Ours-WHAM reduces mean G-MPJPE by 80.3\% relative to SLAHMR~\cite{slahmr} and by 87.4\% relative to GLAMR~\cite{glamr}. After aligning each player independently within each window, Ours-WHAM achieves 61.0\% lower than SLAHMR's error and 52.5\% of GLAMR's error. Our pipeline achieves comparable global reconstruction performance with either WHAM~\cite{wham} or GVHMR~\cite{gvhmr}, with GVHMR yielding slightly better pose accuracy. GLAMR~\cite{glamr} reconstructions have been widely used for evaluation~\cite{motionX,m3gpt,genmo}. Together, these results support using our reconstructions as training targets and evaluation references for multi-person motion forecasting.

\begin{table}[t]
\centering
\footnotesize
\setlength{\tabcolsep}{2pt}
\resizebox{\columnwidth}{!}{%
\begin{tabular}{@{}lccccc@{}}
\toprule
Method & PA-MPJPE & G-MPJPE & G-MPJPE$_{pp}$ & Drift & Drift$_{pp}$ \\
       & (mm) & (mm) & (mm) & (cm/m) & (cm/m) \\
\midrule
\rowcolor{gray!20}
Ours-WHAM & 43.0 / 41.0 & 1580 / 911 & 733 / 542 & 8.8 / 5.6 & 4.1 / 3.4 \\
\rowcolor{gray!20}
Ours-GVHMR & 41.5 / 40.0 & 1579 / 906 & 731 / 540 & 8.8 / 5.6 & 4.1 / 3.3 \\
\midrule
SLAHMR~\cite{slahmr} & 74.4 / 71.9 & 8037 / 7086 & 1875 / 1524 & 44.6 / 40.3 & 10.4 / 9.9 \\
GLAMR~\cite{glamr} & 67.9 / 66.1 & 12533 / 11023 & 1382 / 1159 & 69.5 / 61.0 & 7.7 / 7.0 \\
\bottomrule
\end{tabular}}
\caption{WorldPose reconstruction performance across 200 windows and 2,771 player-windows.
Each entry reports the mean / median. The subscript $pp$ denotes per-person alignment within each window.}
\label{tab:supp_recon}
\end{table}

\section{Dataset}
\paragraph{BASKET~\cite{basket}.} We collect 7,226 fixed 8-second clips, comprising $\sim 151$ individual hours of motion and 75k valid player instances. We split the clips into 5,052 for training, 698 for validation, and 1,476 for testing. No two clips overlap with each other. Each training clip is used once per epoch, and all validation and test clips are evaluated without temporal sampling.

\paragraph{WorldPose~\cite{worldpose}.} We collect 89 soccer clips with an average duration of 34 seconds, totaling approximately 51 minutes of video and 13.4 individual hours of motion. We split the clips into 62 for training, 9 for validation, and 18 for testing. We randomly sample 64 windows per training
clip per epoch and extract validation and test windows with a stride of 20 source frames, yielding approximately 468 and 1,547 windows, respectively.

\paragraph{MultiSports~\cite{multisports}.} We collect 1,277 videos across basketball and soccer, comprising approximately 57 individual hours of motion. The basketball and soccer subsets contain 508 and 769 videos, with average durations of 16.6 and 20.5 seconds, respectively. We split the videos into 895 for training, 258 for validation, and 124 for testing. Each epoch, we randomly sample 80 windows per basketball training video and 10 per soccer training video. We extract validation and test windows with a stride of 20 frames, yielding 4,436 and 2,343 windows, respectively.

\paragraph{GDance~\cite{gdance}.}
We use 1,582 sequences from AIOZ-GDANCE, with an average
duration of 38.0 seconds, comprising approximately 60.5
individual hours of motion. Each sequence contains 2--7
dancers, with 3.7 on average. Following the official split, we use 1,268 sequences for training, 161 for validation, and 153 for testing, excluding sequences shorter than 200 frames. We extract 200-frame windows with a stride of 50 frames, yielding 24,716 training, 2,939 validation, and 2,960 test windows.

\paragraph{Humans-in-Kitchens~\cite{hik}.}
HiK contains four continuous kitchen recordings totaling
7.3 hours and approximately 44.8 individual hours of motion. We extract 200-frame windows with a stride of 50 frames and retain those containing at least six people throughout, with at least two people each walking a total distance of at least 1.5 meters. The retained windows cover 2.6 hours
of recordings and approximately 22.0 individual hours of motion.
We temporally split each recording into 70/15/15\%
training/validation/test partitions, removing boundary
windows to ensure a gap of at least two window lengths
between partitions. This yields 2,568 training, 531 validation, and 544 test windows.

\paragraph{Wusi~\cite{social-ch}.}
We use 318 sequences from the Wusi Basketball Training Dataset~\cite{social-ch}, captured at 25 FPS, with an average duration of 7.4 seconds, comprising approximately 3.3 individual hours of motion. Each sequence contains 5 players performing intense basketball drills, represented as 15-joint 3D skeletons. Since no official validation split is provided, we split at the sequence level with an 8:1:1 ratio, using 254 sequences for training, 32 for validation, and 32 for testing, excluding sequences shorter than 100 frames. We extract non-overlapping 200-frame (8-second) windows, using the first 6 seconds as observation and the last 2 seconds as prediction target; for windows with fewer than 150 observed frames, the missing leading frames are padded and masked. This yields 286 training, 34 validation, and 37 test windows.

\section{Group-level behavioral analyses}
In Section~\ref{sec:downstream_analysis}, we introduce analyses on group style and relational roles, and show the performance in Figure~\ref{fig:analysis}. We provide more details in this section.

\paragraph{Group skill patterns.} 

We randomly select 2,890 NBA and NCAA clips from Basket~\cite{basket}. We split the data by source video so that all clips from a given video belong to a single split. The training set contains 1,445 clips (600 NBA, 845 NCAA), the validation set contains 723 (315 NBA, 408 NCAA), and the test set contains 722 (283 NBA, 439 NCAA). 

To test whether forecasts capture league-specific patterns of play, we train separate NBA and NCAA forecasters using the same training protocol and freeze both for league classification. We train the NBA and NCAA forecasters on 1,871 and 2,465 additional clips, respectively. These clips and their source videos are disjoint from the 2,890 clips used for league classification. For each 8s motion sequence, both models observe the first 6s and forecast all players' motion over the final 2s. A shared encoder embeds both forecasts, while a separate encoder embeds the ground-truth future. For each player, we compute the latent difference between each forecast and the ground-truth future, then concatenate the two differences. A Transformer encoder uses the full 8s sequence to assign one weight to each player. The classifier uses the weighted differences to predict whether the sequence comes from the NBA or NCAA.

To test whether the learned representations capture league-specific patterns, we train a linear probe on each model’s final hidden representation to predict the league (models in Table~\ref{tab:motion_forecasting}). We train each probe for up to 1,000 epochs with an early-stopping patience of 50 epochs.

\paragraph{Dance form metrics.}
To test whether forecasts follow group form, we evaluate the forecasts from the same test set as Table~\ref{tab:motion_forecasting} with two metrics. 
\begin{itemize}
    \item \textbf{Formation change accuracy.} For each eligible dancer pair, we use the slope of their distance over time to classify the pair as approaching (below $-0.05$\,m/s), separating (above $0.05$\,m/s), or stable (otherwise). We report the percentage of forecast labels that match the ground truth, averaged over scenes.

    \item \textbf{Movement direction similarity.} For each dancer, we estimate a 2D velocity from the per-axis slopes of their position relative to the group center, computed separately for the forecast and ground truth. We score dancers whose ground-truth relative speed exceeds $0.05$\,m/s using cosine similarity between the two velocities. A static forecast (relative speed $\leq 10^{-6}$\,m/s) receives a score of zero. We average first over scored dancers in each scene, then over the 1,831 scenes with at least one scored dancer.
\end{itemize}

\paragraph{Relational roles.}
To test whether forecasts capture team roles, we train a six-layer Transformer on ground-truth motion to distinguish teammates from opponents. The Transformer encodes 2s of motion per player across time and players, and an MLP predicts a teammate score for each player pair. We train for up to 60 epochs with early stopping based on validation pairwise accuracy. At test time, we apply the trained model to forecast motion and use spectral clustering on the predicted pairwise scores to assign players to teams.

For team classification linear probe, we use the same probing feature as the group skill classification. We project each player's feature with a shared linear map and take the dot product of the two projections to predict the team relationship of the pair. The model is trained for up to 300 epochs, with early stopping on validation pairwise accuracy. During inference the model predicts all the pairwise relationships and applies spectral clustering to determine the final assignment.

We use GPT-4o~\cite{gpt4} to generate pseudo-labels for team affiliation. For all three datasets, we use the same videos and data splits as in Table~\ref{tab:motion_forecasting}. For each tracklet, we provide player crops from its first and last frames within the window. We use separate prompts for basketball and soccer, as shown below.

\begin{tcolorbox}[breakable, boxrule=0.2mm, title=Basketball (Basket and MultiSports)]
\textbf{System:} You are assisting with a basketball computer-vision QA task. You will be shown cropped images of tracked players from two different moments in a short clip: the first frame and the last frame in which each tracklet id is visible. For every tracklet id you will see two crops labeled `first frame' and `last frame'. Answer three questions:
(1) For every tracklet id, do the first-frame crop and last-frame crop still show the same person -- i.e.\ did the tracking bounding box drift onto a different player, a referee, or the background between the two frames? Answer same\_player as true if they clearly show the same player, false if they clearly show a different player (or the box is on a referee, the crowd/background, or otherwise not the tracked player), or null if you cannot tell confidently either way.
(2) For every unordered pair of tracklet ids, decide whether the two players are on the same team (same jersey color/appearance). Only after judging all pairs, use those pairwise judgments to split all tracklet ids into exactly two teams that are mutually consistent with the pairwise answers.
(3) Fill in final\_output LAST, after everything else: a single line starting with the literal text `FINAL OUTPUT ' followed by a Python-literal list of exactly three items -- a dict mapping every tracklet id to its question-(1) same\_player value (true, false, or null), then the team\_a list from question (2), then the team\_b list from question (2). Do not omit any tracklet id from the dict, and do not drop or shorten the bbox\_consistency/team\_assignment reasoning to make room for this -- final\_output only summarizes what you already answered above, it replaces nothing.
Respond ONLY with JSON matching the provided schema.

 \textbf{User:} This clip has \{$N$\} tracked players with crops at both the first and last valid frame. Tracklet ids: \{ids\}. Then, for every tracklet: Tracklet \{id\} -- first frame crop: \texttt{<image>} Tracklet \{id\} -- last frame crop: \texttt{<image>}. Finally: Now answer all three parts for tracklet ids \{ids\}: (1) bbox/identity consistency per tracklet id (same\_player is true/false/null), (2) judge every one of these pairs for same-team membership first: \{pairs\}, then output team\_a/team\_b consistent with your pairwise judgments, covering every tracklet id exactly once, and (3) final\_output: `FINAL OUTPUT ' followed by a Python-literal list of [\{tracklet\_id: same\_player\_value (true/false/null) for every id in \{ids\}\}, team\_a, team\_b].

 \textbf{Assistant:} JSON with the per-tracklet same\_player answers, the pairwise same\_team answers, team\_a, team\_b, and the final\_output line.
\end{tcolorbox}

\begin{tcolorbox}[breakable, boxrule=0.2mm, title=Soccer (WorldPose)]
\textbf{System:} You are assisting with a soccer (football) computer-vision QA task. You will be shown cropped images of tracked players from two different moments in a short clip: the first frame and the last frame in which each tracklet id is visible. For every tracklet id you will see two crops labeled `first frame' and `last frame'. Answer three questions:
(1) For every tracklet id, do the first-frame crop and last-frame crop still show the same person -- i.e.\ did the tracking bounding box drift onto a different player, a referee, or the background between the two frames? Answer same\_player as true if they clearly show the same player, false if they clearly show a different player (or the box is on a referee, the crowd/background, or otherwise not the tracked player), or null if you cannot tell confidently either way.
(2) For every unordered pair of tracklet ids, decide whether the two players are on the same team (same jersey color/appearance). Referees and goalkeepers wear a jersey color distinct from both outfield teams' colors -- if a tracklet is a referee or a goalkeeper, it does not belong to either team; put it in refs\_or\_goalkeeper instead of team\_a/team\_b, and do not let it force a pairwise same\_team=true match with an outfield player just because it's on the same side of the pitch. Only after judging all pairs, use those pairwise judgments to split the outfield tracklet ids into exactly two teams that are mutually consistent with the pairwise answers, with every remaining (non-outfield) tracklet id in refs\_or\_goalkeeper -- team\_a, team\_b, and refs\_or\_goalkeeper together must cover every tracklet id exactly once.
(3) Fill in final\_output LAST, after everything else: a single line starting with the literal text `FINAL OUTPUT ' followed by a Python-literal list of exactly four items -- a dict mapping every tracklet id to its question-(1) same\_player value (true, false, or null), then the team\_a list from question (2), then the team\_b list from question (2), then the refs\_or\_goalkeeper list from question (2). Do not omit any tracklet id from the dict, and do not drop or shorten the bbox\_consistency/team\_assignment reasoning to make room for this -- final\_output only summarizes what you already answered above, it replaces nothing.
Respond ONLY with JSON matching the provided schema.

 \textbf{User:} This clip has \{$N$\} tracked players with crops at both the first and last valid frame. Tracklet ids: \{ids\}. Then, for every tracklet: Tracklet \{id\} -- first frame crop: \texttt{<image>} Tracklet \{id\} -- last frame crop: \texttt{<image>}. Finally: Now answer all three parts for tracklet ids \{ids\}: (1) bbox/identity consistency per tracklet id (same\_player is true/false/null), (2) judge every one of these pairs for same-team membership first: \{pairs\}, then output team\_a/team\_b/refs\_or\_goalkeeper consistent with your pairwise judgments -- referees and goalkeepers wear a distinct jersey color from both outfield teams and go in refs\_or\_goalkeeper, not team\_a/team\_b -- covering every tracklet id exactly once across the three lists, and (3) final\_output: `FINAL OUTPUT ' followed by a Python-literal list of [\{tracklet\_id: same\_player\_value (true/false/null) for every id in \{ids\}\}, team\_a, team\_b, refs\_or\_goalkeeper].

 \textbf{Assistant:} JSON with the per-tracklet same\_player answers, the pairwise same\_team answers, team\_a, team\_b, refs\_or\_goalkeeper, and the final\_output line.
\end{tcolorbox}

\end{document}